%% file: main.tex
\documentclass[11pt]{article}

\usepackage[T1]{fontenc}
\usepackage[utf8]{inputenc}
\usepackage[a4paper,left=0.865in,right=0.865in,top=1in,bottom=1.25in,headheight=18.4pt,headsep=6.4pt,footskip=42pt]{geometry}
\usepackage{amsmath,amssymb}
\usepackage{graphicx}
\usepackage{fontawesome5}
\usepackage{booktabs}
\usepackage{array}
\usepackage{tabularx}
\usepackage{enumitem}
\usepackage{xcolor}
\usepackage{microtype}
\usepackage{listings}
\usepackage{tikz}
\usetikzlibrary{arrows.meta,positioning,calc}
\usepackage{placeins,flafter,needspace}
\usepackage[colorlinks=true,linkcolor=blue!45!black,citecolor=blue!45!black,urlcolor=blue!45!black]{hyperref}
\usepackage[capitalize,noabbrev]{cleveref}
\usepackage[numbers,sort&compress]{natbib}
\usepackage{report_style}
\usepackage{tcolorbox}
\tcbuselibrary{skins,breakable,listings,raster}

\newcommand{\FastWAM}{Fast-WAM}

\newcommand{\SR}{\mathrm{SR}}

\lstdefinelanguage{YAML}{
  comment=[l]{\#},
  morestring=[b]",
  morestring=[b]',
  sensitive=false,
}
\definecolor{cardsurface}{RGB}{247,250,253}
\definecolor{cardedge}{RGB}{208,224,238}
\definecolor{cardaccent}{RGB}{52,118,176}
\definecolor{codecomment}{RGB}{122,150,172}
\definecolor{codekey}{RGB}{28,74,116}
\definecolor{chipbg}{RGB}{236,244,251}
\definecolor{chipedge}{RGB}{198,219,236}
\definecolor{codetag}{HTML}{B4702A}        
\definecolor{linkmark}{RGB}{176,58,26}
\definecolor{cardink}{HTML}{1F2933}        
\definecolor{codeink}{HTML}{2E3D4D}        
\definecolor{commentgrey}{HTML}{7A8896}
\definecolor{fileblue}{HTML}{74AAD4}       
\definecolor{filegreen}{HTML}{8FBA7E}      
\definecolor{markref}{HTML}{2E7CBA}\definecolor{markrefbg}{HTML}{E3EEF8}        
\definecolor{marksignal}{HTML}{BF5F3B}\definecolor{marksignalbg}{HTML}{FBE8E0}  
\definecolor{markstage}{HTML}{3B8756}\definecolor{markstagebg}{HTML}{E3F1DF}    
\definecolor{marknode}{HTML}{7257B3}\definecolor{marknodebg}{HTML}{EBE6F7}      

\newcommand{\codefont}{\usefont{T1}{RobotoMono-TLF}{m}{n}}
\newcommand{\codefontbold}{\usefont{T1}{RobotoMono-TLF}{b}{n}}
\newcommand{\codefontit}{\usefont{T1}{RobotoMono-TLF}{m}{it}}
\newcommand{\codecommentfont}{\usefont{T1}{qhv}{m}{it}}

\lstdefinestyle{card}{
  language=YAML,
  basicstyle=\codefont\color{codeink},
  commentstyle=\codecommentfont\color{commentgrey},
  stringstyle=\color{codeink},
  morekeywords=[1]{root_uri,source_key,roles,signals,filter_overrides,executor,pipeline,group,stages,type,config,overrides,schema_version,scan_uri,selection,nodes,environment,execution,max_in_flight,max_parallel_nodes,name,format,source,storage,id,dataset},
  keywordstyle=[1]{\codefontbold\color{cardink}},
  morekeywords=[2]{MotionlessTrimFilter,SuddenChangeFilter,FKConsistencyFilter},
  keywordstyle=[2]{\codefontbold\color{codetag}},
  escapeinside={(*}{*)},
  columns=fullflexible,
  keepspaces=true,
  showstringspaces=false,
  breaklines=false,
  upquote=true,
  aboveskip=0pt,
  belowskip=0pt,
  lineskip=0.6pt,
  xleftmargin=0.5em,
  xrightmargin=0.2em,
}

\definecolor{linkstage}{RGB}{28,110,84}
\newtcbox{\markbox}[2]{enhanced, on line, arc=1.4pt, boxrule=0pt, boxsep=0pt, left=2pt, right=2pt,
  top=0.4pt, bottom=0.4pt, colback=#1, colframe=#1, before upper={\codefontbold\color{#2}}}
\newtcbox{\badgebox}[2]{enhanced, on line, arc=2.6pt, boxrule=0pt, boxsep=0pt, left=3.6pt, right=3.6pt,
  top=1.5pt, bottom=0.6pt, colback=#1, colframe=#1, before upper={\codefontbold\fontsize{6.0}{7.2}\selectfont\color{#2}}}
\newtcbox{\keybox}[2]{enhanced, on line, arc=1.9pt, boxrule=0pt, boxsep=0pt, left=3.4pt, right=3.4pt,
  top=1.4pt, bottom=0.6pt, colback=#1, colframe=#1, before upper={\codefontbold\fontsize{6.5}{7.6}\selectfont\color{#2}}}
\newcommand{\lkf}[1]{\markbox{markrefbg}{markref}{#1}\kern-1.2pt}
\newcommand{\lks}[1]{\markbox{marksignalbg}{marksignal}{#1}\kern-1.2pt}
\newcommand{\lkg}[1]{\markbox{markstagebg}{markstage}{#1}\kern-1.2pt}
\newcommand{\lkn}[1]{\markbox{marknodebg}{marknode}{#1}\kern-1.2pt}
\newcommand{\filebadge}[2]{\badgebox{#1}{white}{#2}}

\tcbset{
  facetcardbase/.style={
    enhanced,
    colback=cardsurface,
    colframe=cardedge,
    boxrule=0.45pt,
    arc=3pt,
    outer arc=3pt,
    left=0.4em, right=0.4em, top=0.4em, bottom=0.45em,
    fonttitle=\ttfamily\scriptsize\bfseries,
    coltitle=white,
    colbacktitle=cardaccent,
    titlerule=0pt,
    toptitle=0.36em, bottomtitle=0.36em,
    lefttitle=0.8em, righttitle=0.6em,
  },
  facetcard/.style={
    facetcardbase,
    breakable,
    before skip=1.0em, after skip=1.15em,
    left=0.5em, right=0.5em, top=0.55em, bottom=0.6em,
    toptitle=0.42em, bottomtitle=0.42em,
    borderline west={2.6pt}{0pt}{cardaccent},
  },
  facetcardcolumn/.style={
    enhanced,
    colback=white, colframe=fileblue!32, boxrule=0.4pt,
    arc=5pt, outer arc=5pt,
    left=7pt, right=6pt, top=5pt, bottom=6pt,
    fonttitle=\codefontbold\fontsize{7.9}{10}\selectfont,
    coltitle=cardink,
    colbacktitle=fileblue!18,
    titlerule=0pt,
    toptitle=3.8pt, bottomtitle=3.8pt,
    lefttitle=9.2pt, righttitle=6pt,
    before skip=0pt, after skip=0pt,
  },
  facetlegend/.style={
    enhanced,
    blanker,
    left=0.2em, right=0.2em, top=0.3em, bottom=0.15em,
    before skip=0.25em, after skip=0.1em,
  },
}

\lstdefinestyle{cardcolumn}{
  style=card,
  basicstyle=\codefont\fontsize{7.8}{9.4}\selectfont\color{codeink},
  commentstyle=\codefontit\fontsize{7.7}{9.4}\selectfont\color{commentgrey},
  lineskip=1.0pt,
  xleftmargin=0.35em,
  xrightmargin=0pt,
}

\usepackage{colortbl}
\definecolor{zebra}{RGB}{243,246,249}
\definecolor{modDepth}{HTML}{D8914E}
\definecolor{modNormal}{HTML}{EECE7E}
\definecolor{modEdge}{HTML}{E4C09C}
\definecolor{modFlow}{HTML}{DBC520}
\definecolor{modInstance}{HTML}{7DC8E6}
\definecolor{modDINOv2}{HTML}{35AECD}
\definecolor{modCLIP}{HTML}{2D8BC4}
\definecolor{modSubtask}{HTML}{E68086}
\definecolor{modCameraPose}{HTML}{A38BC9}
\definecolor{modEETrace}{HTML}{BC83B8}
\newcommand{\pchip}[1]{\textcolor{mod#1}{\rule[0.12em]{0.58em}{0.58em}}\hspace{0.42em}}
\newcommand{\titem}{\par\noindent\hangindent=0.95em\hangafter=1\textcolor{cardaccent}{\textbullet}\hspace{0.5em}\ignorespaces}
\newcommand{\titemx}{\par\vspace{1.4pt}\noindent\hangindent=0.95em\hangafter=1\textcolor{cardaccent}{\textbullet}\hspace{0.5em}\ignorespaces}
\newcommand{\tabnote}[1]{\par\smallskip\parbox{\linewidth}{\raggedright #1}}

\newcounter{facetlisting}
\newtcblisting{facetcode}[2][]{
  facetcard,
  listing style=card,
  listing only,
  title={#2},
  #1
}

\newcommand{\facetlistingcaption}[2]{%
  \refstepcounter{facetlisting}%
  \label{#1}%
  \par\vspace{0.15em}%
  {\footnotesize\color{black!72}%
   {\codefontbold\color{cardaccent}Listing~\thefacetlisting.}\enspace #2\par}%
}

\usepackage{xspace}
\usepackage{marvosym} 

\newcommand{\corr}{\textsuperscript{\Letter}}
\newcommand{\cofirst}{\textsuperscript{*}}
\newcommand{\authnote}[2]{%
  \begingroup
    \renewcommand{\thefootnote}{#1}%
    \footnotetext{#2}%
    \addtocounter{footnote}{-1}%
  \endgroup
}
\newcommand{\ours}{\texttt{FACET}\xspace}

\title{FACET: An Efficient Toolkit for Robotics Dataset \\ Filtering and Multimodal Annotation}
\author{
Yu Liu\cofirst,
Feng Jiang\cofirst,
Zhengbang Zhu\cofirst,
Yufei Xue,
Yiming Sun,
Yue Xin,
Yang Tang,
Zhe Cao,\\
Zizun Li,
Yingxian Xu,
Tao Lu,
Haoyu Guo,
Weinan Zhang,
Ming Zhou\corr
}

\begin{document}
\maketitle

\authnote{*}{These authors contributed equally to this work.}
\authnote{\Letter}{Corresponding author: Ming Zhou (\texttt{zhouming@pjlab.org.cn})}

\input{sections/abstract}

{\centering\small
\href{https://sage-physicalai.github.io/FACET-HOMEPAGE/}{\raisebox{-2.4pt}[12pt][0pt]{\includegraphics[height=12pt]{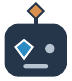}}~{\ttfamily Homepage}} \;\textbar\;
\href{https://github.com/Sage-PhysicalAI/FACET}{{\color{black}\faGithub}~{\ttfamily Code}} \;\textbar\;
\href{https://huggingface.co/datasets/InternRobotics/FACET}{\raisebox{-1.6pt}[10pt][0pt]{\includegraphics[height=10pt]{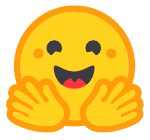}}~{\ttfamily Data}}\par}

\vfill
\begin{figure}[!ht]
  \centering
  \includegraphics[width=0.95\linewidth,keepaspectratio]{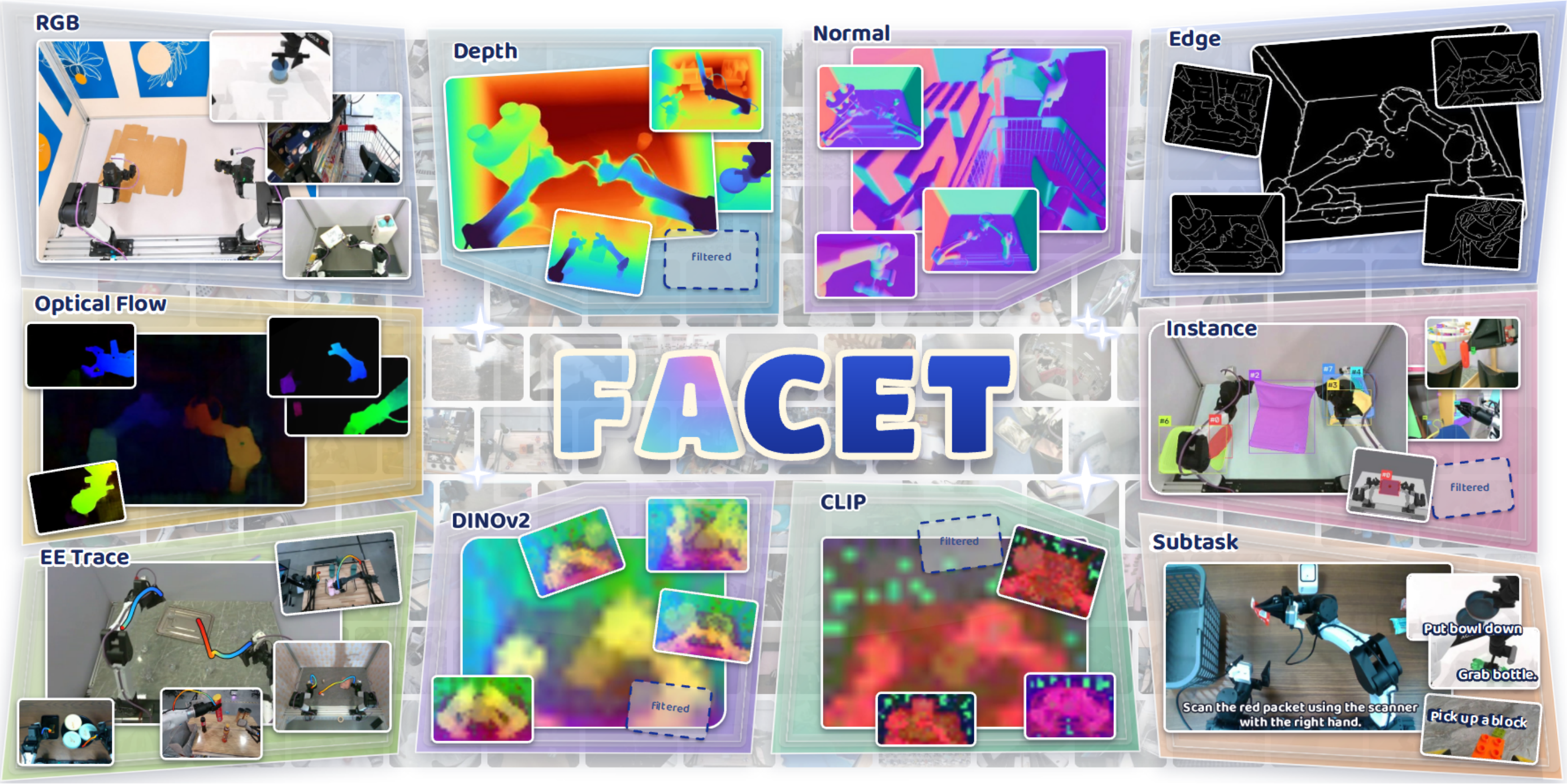}
  \caption{\textbf{Illustrative source observations and annotation modalities.} Dashed outlines denote illustrative filtered samples.}
  \label{fig:annotation-overview}
\end{figure}
\vspace{30pt}
\clearpage

\input{sections/introduction}
\input{sections/overview}
\input{sections/data_curation}
\input{sections/annotation_pipeline}
\input{sections/experiments}
\input{sections/conclusion}

\bibliographystyle{plainnat}
\bibliography{refs}

\appendix
\crefalias{section}{appendix}
\input{sections/appendix}

\end{document}

%% file: sections/abstract.tex
\begin{abstract}
Large, diverse datasets are central to developing general-purpose robot models. However, data aggregated from multiple sources often contain redundant, anomalous, or inconsistent segments, and different learning objectives require supervision that raw observations and actions do not provide. Workflows that couple cleaning with dataset rebuilding, or lack unified source alignment, make prior results hard to reuse and combine. 
We introduce FACET, a composable toolkit that decouples filtering and multimodal annotation into two independently configurable pipelines operating on unchanged source recordings. Anchoring outputs to original source coordinates lets filtering results and annotations be updated, reused, and composed into logical training views without recomputing unaffected artifacts. 
FACET provides ten filtering methods and ten annotation products, with layered declarative configurations and isolated model runtimes for easy extension.
On 6,400 ABC-130K episodes, two-level parallel filtering achieves a $16.8\times$ speedup over a single process, excluding preparation, queueing, and uploads. On an AgiBotWorld subset, the fastest CLIP configuration achieves a $3.43\times$ speedup over its one-in-flight reference. In a single-seed RoboTwin study with identical evaluation scenes across variants, four dense geometry and motion recipes have higher observed success rates than the baseline in both settings.

\end{abstract}

%% file: sections/introduction.tex
\section{Introduction}
\label{sec:introduction}

Robot learning is progressing from task-specific policies toward general-purpose foundation models, with the scale and diversity of training data becoming increasingly important to this transition~\cite{octo2024,kim2024openvla,intelligence2025pi_}. Growing efforts in data collection and sharing have made it possible to aggregate demonstrations across different robot embodiments, tasks, and environments, providing a foundation for more generalizable robotic capabilities~\cite{o2024open,khazatsky2024droid,world2025agibot}. However, increasing dataset size does not necessarily yield a corresponding increase in effective training information~\cite{hejna2025robot,agia2025cupid}. Data collected from diverse sources may vary in quality and consistency, often containing redundant, anomalous, or inconsistent segments~\cite{shi2026diversity,yuan2026qwenrobotmanip}. Meanwhile, different learning objectives may require explicit supervision for geometry, motion, semantics, or temporal structure that raw observations and actions do not directly provide~\cite{zawalski2024robotic,zhang2025dreamvla,li2026egowam}. Effectively utilizing large-scale robot data therefore calls for infrastructure that supports flexible data selection and the generation of supervision for different learning objectives.    

These requirements motivate two complementary operations. \textbf{Filtering} identifies timesteps, intervals, or episodes to exclude and records the supporting evidence, while \textbf{annotation} derives additional representations or prediction targets from source recordings. Filtering determines which samples a learner can use, whereas annotation determines what supervision is available. Since neither depends on the other's output, both can run directly on the same unchanged recordings. In practice, a single robot dataset often supports multiple downstream models with distinct quality requirements and supervision recipes, from dense geometry for world models to subtask labels for hierarchical policies. Keeping filtering and annotation independent therefore lets practitioners tighten selection rules without regenerating valid annotations, or add new supervision modalities without rerunning quality checks.

Existing tools address different parts of this workflow. SCIZOR~\cite{zhang2026scizor} targets self-supervised selection and deduplication, while FLORA~\cite{leng2026flora} and RoboAtom~\cite{wei2026roboatom} specialize in temporal segmentation with language or reward labels.
More broadly, ARES~\cite{phillips2025ares} centers on database-backed VLM evaluation, annotation, and slice export, whereas Cosmos Curator~\cite{nvidia2025cosmoscurator} provides distributed splitting, deduplication, and text curation for physical AI.
Supporting both filtering and multimodal annotation on the same recordings, however, raises three challenges. 
First, when filtering criteria evolve and annotations are produced at different temporal granularities, aligning and combining these outputs without repeatedly rebuilding the dataset is difficult. Second, variations in recorded fields and robot embodiments, along with potential environment conflicts across annotation models, complicate unified configuration and extension. Third, tools built for standalone clips or single episodes handle shared multi-episode files poorly, causing repeated reads and decoding while leaving GPUs idle.

To address these challenges, we introduce \ours, a composable toolkit for robot data preparation. \ours organizes data filtering and multimodal annotation into two independently configurable and executable pipelines that operate on unchanged source recordings. All outputs remain anchored to their original timesteps, intervals, or episodes in their native formats, so artifacts can be reused and combined without rebuilding the source dataset.
\ours provides ten filtering methods and ten annotation products covering trajectory and visual quality checks, cross-modal consistency, scene geometry, motion, visual representations, and task-level supervision. Separate configuration files decouple dataset mapping, method parameters, and execution settings, while isolated runtimes let annotation models with conflicting dependencies share one workflow. The Data Filtering Pipeline (DFP) groups work by input file and runs filters in parallel. The Data Annotation Pipeline (DAP) supports file-based reuse and can overlap preparation, inference, and writing for episode tasks. In a single-seed RoboTwin study~\citep{Mu_2025_CVPR,chen2025robotwin}, four dense geometry and motion recipes show positive descriptive differences in both closed-loop settings. All variants are evaluated on the same scenes, but each variant is a single training run, so the study does not establish that the gains generalize across training runs.\looseness=-1

\Needspace{4\baselineskip}
Our main contributions are as follows.
\begin{itemize}[leftmargin=1.4em,itemsep=3pt,topsep=4pt]
    \item \textbf{A composable framework for robot data preparation.} We introduce \ours, which decouples data filtering and multimodal annotation into independent pipelines operating on unchanged source recordings. By preserving correspondence with original source coordinates, filtering results and annotations can be independently updated, reused, and combined into logical training views without rebuilding the source dataset.
    \item \textbf{Unified configuration and extensible modules.} Separate configuration files decouple dataset adaptation, method parameters, and execution settings, while isolated runtimes let models with conflicting dependencies coexist in one workflow. On this interface, \ours ships ten filtering methods and ten annotation products, simplifying cross-dataset reuse and the integration of new components.
    \item \textbf{Efficient data processing at scale.} DFP applies trajectory checks to over 6,700 hours of real and simulated data. On 6,400 ABC-130K episodes~\citep{allshire2026abc}, two-level parallelism delivers a $16.8\times$ execution-time speedup over one process. For annotation, the best measured configuration is $3.43\times$ faster than the one-in-flight reference for CLIP on AgiBotWorld~\citep{world2025agibot}.
\end{itemize}

%% file: sections/overview.tex
\Needspace{5\baselineskip}
\section{Overview}
\label{sec:overview}

\subsection{End-to-End Workflow}

\begin{figure}[!t]
  \centering
  \includegraphics[width=\linewidth,height=0.55\textheight,keepaspectratio,trim=36 140 4 6,clip]{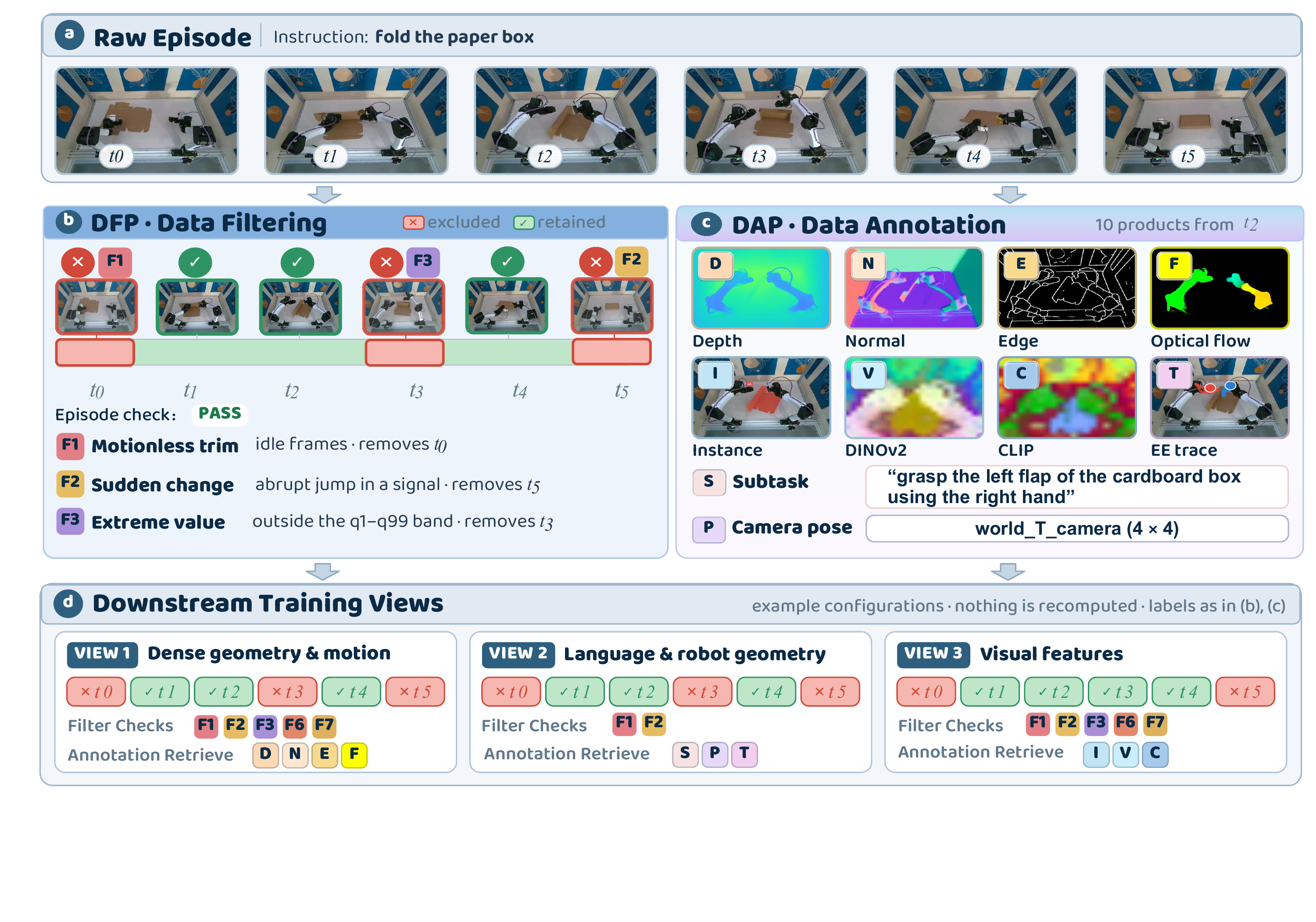}
  \caption{\textbf{From source recordings to a training view.} (a) A source episode contains synchronized observations, states, actions, and a task instruction; six sampled instants, $t_0$ to $t_5$, illustrate its progression. (b) DFP checks the whole episode and marks exclusion intervals with their reasons. (c) DAP independently generates ten annotation products from the same source. (d) A downstream training view applies a selection of checks and retrieves a selection of annotations; three example views are shown.}
  \label{fig:toolkit-framework}
\end{figure}

\ours consists of two complementary pipelines: the \textbf{Data Filtering Pipeline (DFP)} and the \textbf{Data Annotation Pipeline (DAP)}. DFP runs configurable filters over the recordings, identifies the intervals to exclude, and records the reasons and supporting evidence. DAP applies selected annotation methods to generate additional representations and supervision, such as geometry, motion, semantics, and task structure. The two are decoupled in execution: both read the same unmodified source recordings and neither consumes the other's output, so users can filter, annotate, or do both. Their results are brought together only at the end, in a training view built through source references.
Figure~\ref{fig:toolkit-framework} gives an overview of this workflow.

\ours first maps numerical fields, camera streams, and task metadata into a common episode view through the dataset configuration. When multiple episodes share storage files, as in LeRobot v3~\citep{capuano2025lerobotv3}, dataset metadata recovers episode boundaries and timing, and source identifiers preserve the original episode, camera, and frame coordinates. Both pipelines anchor their outputs to these coordinates, and the source data is never rewritten: exclusion intervals are only a selection policy applied when a training view is built, and annotations attach to the recordings at their native granularity.

A downstream consumer composes these results into a training view, applying the exclusion policy and retrieving the annotations it needs. Figure~\ref{fig:toolkit-framework} illustrates this on one episode. The checks remove $t_0$, $t_3$, and $t_5$ among the sampled instants, and the retained frames of the whole episode form two disjoint segments. These must not be joined into one sequence, because observation histories, action targets, and pairwise annotations are valid only within the retained source boundaries. The view is purely logical, so the source data and both pipelines' outputs remain available for other uses.

\enlargethispage{\baselineskip}
Beyond this shared data interface, both pipelines follow the same system-level design. First, configuration is layered by concern: a dataset configuration states where the data lives and what each field means, a filter or annotation-node configuration sets algorithm parameters, and a run configuration composes them and controls execution. Switching datasets, retuning a threshold, or enabling a new method therefore touches a single file. DAP additionally declares a separate runtime for each annotation model, so models with conflicting dependencies can run in the same job. Second, each pipeline chooses work units to balance input reuse and concurrency. DFP groups episodes by Parquet file. For dense video products, DAP can group work by video file to reuse input access or schedule episodes separately to overlap preparation and writing with inference. Sections~\ref{sec:data-curation} and~\ref{sec:annotation} detail these designs.

\subsection{Formulation}
We now formalize this workflow, in particular how the outputs of DFP and DAP stay tied to the source recordings and combine into a training view.

\paragraph{Source dataset.}
Let $N$ be the number of episodes and $T_i$ the number of recorded steps in episode $i$. The source dataset is
\begin{equation}
  \begin{aligned}
    \mathcal{D}_{\mathrm{raw}}
      &= \left(\mathcal{M},\{\tau_i\}_{i=1}^{N}\right),\\
    \tau_i
      &= \bigl((\mathbf{o}_{i,t},\mathbf{s}_{i,t},
                 \mathbf{a}_{i,t},\ell_{i,t})\bigr)_{t=0}^{T_i-1}.
  \end{aligned}
  \label{eq:source-dataset}
\end{equation}
Here $\mathbf{o}_{i,t}$ denotes the available camera observations, $\mathbf{s}_{i,t}$ the robot state, $\mathbf{a}_{i,t}$ the action, and $\ell_{i,t}$ the instruction resolved from the task metadata, which is constant within a single-instruction episode. The index $t$ always refers to the original recorded step. The metadata $\mathcal{M}$ specifies the feature schema, the original dataset and episode identifiers, and how numerical records, camera streams, and timestamps correspond. This is a logical view of the data, since LeRobot v3 physically stores multiple episodes in shared Parquet and video files and recovers episode boundaries from metadata~\cite{huggingface_lerobotv3_docs}.

\paragraph{Pipeline operators.}
With the selected methods and settings fixed, the two pipelines produce
\begin{equation}
  \begin{aligned}
    (\mathcal{I}^{-},\mathcal{E})
      &= \operatorname{DFP}(\mathcal{D}_{\mathrm{raw}}),\\
    \mathcal{Z}
      &= \operatorname{DAP}(\mathcal{D}_{\mathrm{raw}}).
  \end{aligned}
  \label{eq:toolkit-operators}
\end{equation}
Here $\mathcal{I}^{-}=\{\mathcal{I}^{-}_i\}_{i=1}^{N}$ gives the exclusion intervals of each episode, and $\mathcal{E}$ records the events, reasons, and supporting evidence behind them. An interval $[b,e)$ covers the original frames $b,\ldots,e-1$, and excluding a whole episode corresponds to $[0,T_i)$. Only findings that the configured policy marks for exclusion enter $\mathcal{I}^{-}$, so a diagnostic event need not remove any data. From these intervals we derive a binary mask $\mathbf{m}_i=(m_{i,0},\ldots,m_{i,T_i-1})$ with $m_{i,t}=0$ inside an exclusion interval and $m_{i,t}=1$ otherwise.

On the annotation side, $\mathcal{Z}=\{\mathcal{Z}_i\}_{i=1}^{N}$ associates each episode with the outputs of the enabled methods. With $K$ annotation products, $\mathcal{Z}_i=\{\mathcal{Z}_i^{(k)}\}_{k=1}^{K}$, where each $\mathcal{Z}_i^{(k)}$ is a collection of records with its own source correspondence and native granularity: a depth map is tied to one camera observation, optical flow to a frame pair, a subtask description to a temporal interval, and a camera estimate to its declared frame or shared scope. Each product keeps its own validity information. Because both operators in Eq.~\eqref{eq:toolkit-operators} take the original dataset as input, DAP also annotates frames that DFP excludes. This keeps the two pipelines decoupled: either can be rerun or reconfigured without invalidating the other's outputs, and a later change to the exclusion policy needs no re-annotation.

\paragraph{Processed dataset and training view.}
The combined result is a logical dataset that augments each source episode with its selection mask and annotations:
\begin{equation}
  \mathcal{D}_{\mathrm{processed}}
  =\left(
      \mathcal{M},\,
      \{(\tau_i,\mathbf{m}_i,\mathcal{Z}_i)\}_{i=1}^{N},\,
      \mathcal{E}
    \right).
  \label{eq:toolkit-pipeline}
\end{equation}
Applying DFP alone leaves $\mathcal{Z}$ empty, and applying DAP alone sets every mask $\mathbf{m}_i$ to all ones.

A training view is constructed from $\mathcal{D}_{\mathrm{processed}}$ by selecting the source steps with $m_{i,t}=1$ and retrieving the required annotation products through the original episode, camera, and temporal correspondence. Temporal samples are drawn only within maximal contiguous runs of retained steps, and steps from different runs are never treated as consecutive. In Figure~\ref{fig:toolkit-framework}, for instance, the retained frames of the episode form two such runs, and a temporal sample is never drawn across two of them. Missing or invalid annotations remain distinguishable from usable supervision, and their handling is left to the training recipe.

%% file: sections/data_curation.tex
\Needspace{5\baselineskip}
\section{Data Filtering}
\label{sec:data-curation}

\begin{figure}[!t]
  \centering
  \includegraphics[width=\linewidth,keepaspectratio]{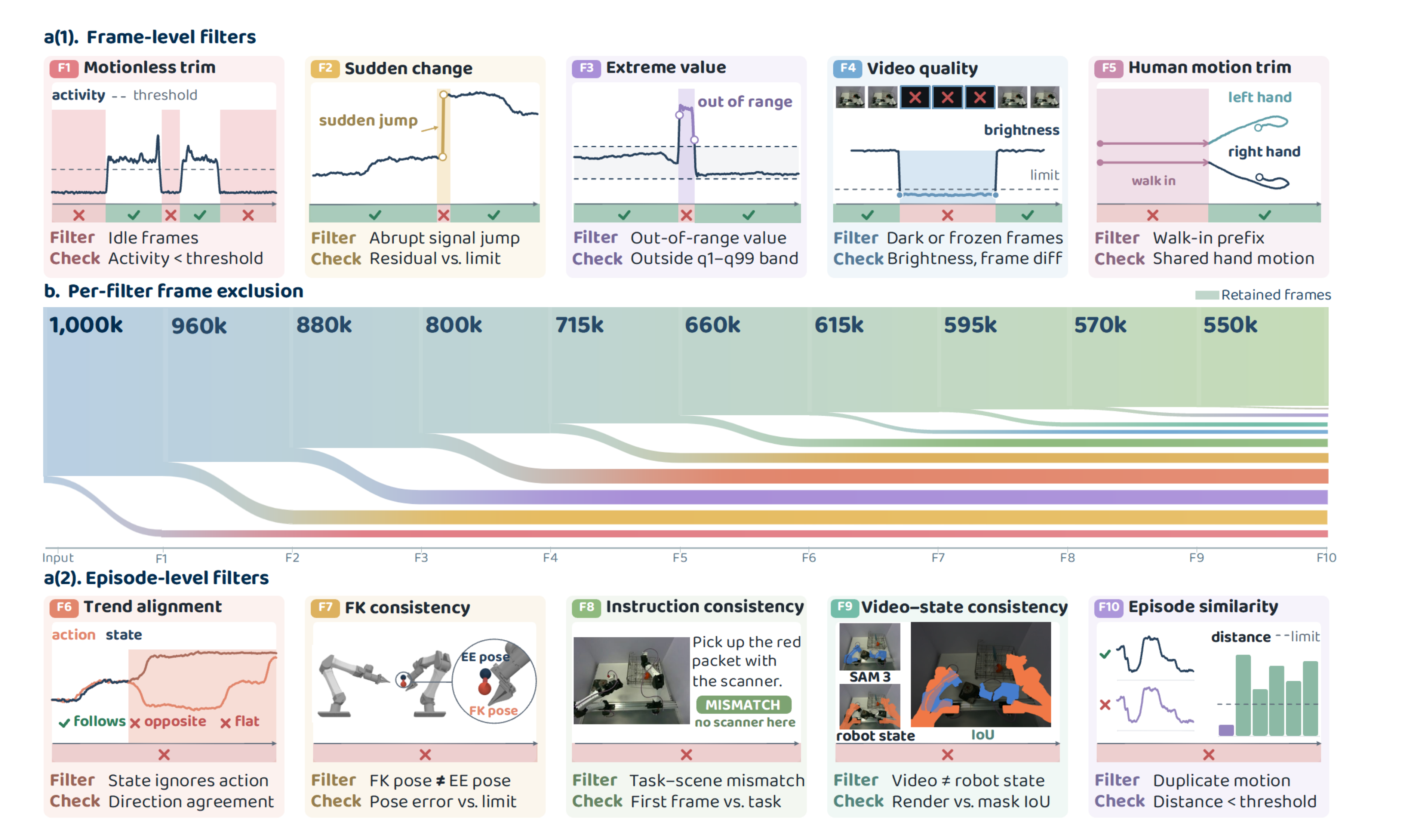}
  \caption{\textbf{Data filtering.} (a) The ten filters in F1–F10 order: frame-level filters in a(1), episode-level in a(2). Each card shows what a filter detects; the bar below is the verdict on the episode (red removed, green kept). (b) Frame exclusion per filter under one example policy, each band coloured by the filter that removes it. Widths, counts and card illustrations are schematic.}
  \label{fig:filter-stages}
\end{figure}

DFP provides ten configurable filters that identify segments to exclude and record the evidence behind each decision. Depending on the problem, a filter can flag a local interval or an entire episode. Figure~\ref{fig:filter-stages} summarizes the mechanisms and evidence used by the ten filters and illustrates how configured exclusion policies reduce the number of usable frames. This section first describes the filtering methods, then their configuration, and finally the engineering optimizations.

\subsection{Filtering Methods}
Aggregating demonstrations from different robots and data sources introduces a wide range of errors and inconsistencies in state, action, and video streams. Following the data-curation principles in Qwen-RobotManip~\citep{yuan2026qwenrobotmanip}, DFP combines numerical and cross-modal checks with trajectory trimming and deduplication. The ten methods below follow the order in Figure~\ref{fig:filter-stages}, and their execution groups and exclusion policies are configurable independently of that order.

\paragraph{Motionless trim.}
Static segments add redundant observations. For valid adjacent state or action measurements, let $\delta_{t,d}=|x_{t+1,d}-x_{t,d}|$. We normalize each dimension by its robust scale and combine the normalized changes into an activity score
\begin{equation}
  s_d=\max\!\left(Q_{0.95}(\{\delta_{t,d}\}_{t\in\mathcal{V}_d}),\epsilon\right),
  \quad a_t=Q_{0.80}\!\left(\{\delta_{t,d}/s_d\}_{d\in\mathcal{V}_t}\right),
  \label{eq:motionless-activity}
\end{equation}
where $Q_p$ denotes a quantile, $\mathcal{V}_d$ and $\mathcal{V}_t$ select valid transitions, and $\epsilon$ is a scale floor. An adaptive threshold locates sustained activity. The retained span runs from the first to the last active step with configurable margins.

\paragraph{Sudden change.}
An abrupt jump in a signal generally does not correspond to real robot motion. Cascaded median filters~\citep{tukey1977eda} and Savitzky--Golay smoothing~\citep{savitzky1964smoothing} yield a local reference $\tilde{x}_t$ for each signal $x_t$, and a sample is flagged when
\begin{equation}
  |x_t-\tilde{x}_t|>\tau_r\quad\land\quad
  \bigl(|\Delta^2 x_t|>\tau_a\;\lor\;|\Delta^3 x_t|>\tau_j\bigr).
  \label{eq:sudden-change}
\end{equation}
The residual and finite-difference thresholds account for signal roles, trajectory range, and robust noise estimates, so fast but smooth motion is not flagged. Non-finite measurements are handled explicitly.

\paragraph{Extreme value.}
A state or action dimension that takes values far outside its typical range within the dataset can destabilize downstream learning. For each eligible dimension $d$, precomputed first and ninety-ninth percentiles from the dataset or a compatible embodiment group define an expanded interval
\begin{equation}
  [L_d,U_d]=[q_{1,d}-\alpha(q_{99,d}-q_{1,d}),\;
  q_{99,d}+\alpha(q_{99,d}-q_{1,d})],
  \label{eq:extreme-value}
\end{equation}
where $\alpha$ controls the margin. Finite measurements outside this interval are flagged. Gripper dimensions are excluded from this test, and non-finite values follow a separate policy.

\paragraph{Video quality.}
Black or undecodable frames and prolonged static video weaken visual supervision. Brightness, frame differences, and video timestamps identify candidates, which are then checked against motion signals. Neighborhoods of gripper transitions can be protected from static removal. In report mode, findings are recorded before visual exclusions are enabled.

\paragraph{Human motion trim.}
Handheld recordings may begin while the operator is still approaching the work area, a stretch that generally contains no valid manipulation. We search the initial trajectory for sustained common horizontal hand motion, requiring directional agreement and constraining hand separation, vertical variation, and relative rotation. The detected boundary determines the prefix to remove, subject to a minimum retained length.

\paragraph{Trend alignment.}
Actions are commands and states are measurements, so action changes typically precede state changes by a few frames. After removing this delay, the two should still follow the same trend. We account for absolute or configured delta-action semantics, smooth the corresponding signals, and search for the offset with the highest correlation. Disagreement in direction on active transitions, or a state that leads the action by too much, is treated as anomalous. Required and optional dimensions follow their configured decision policies.

\paragraph{FK consistency.}
For the same robot, recorded joint readings and end-effector poses should agree under its kinematic model. Given a configured URDF or MJCF model, joint mapping, and end-effector convention, we compare forward-kinematics predictions $(\hat{p}_t,\hat{R}_t)$ with recorded poses $(p_t,R_t)$ at sampled frames using
\begin{equation}
  e_t^{\mathrm{pos}}=\|\hat{p}_t-p_t\|_2,\qquad
  e_t^{\mathrm{rot}}=\operatorname{angle}(\hat{R}_t^{\mathsf T}R_t).
  \label{eq:fk-consistency}
\end{equation}
Translation and rotation errors are aggregated over valid samples per episode and compared with thresholds. The test checks the supplied conventions and does not estimate a calibration.

\paragraph{Instruction consistency.}
The task prerequisites described by an instruction should be visible in the scene. One or more configurable vision--language models, Qwen3-VL~\citep{bai2025qwen3vl} in our configuration, inspect the original first frame from configured views together with the instruction. A visible contradiction can flag the episode, while missing evidence or disagreement yields uncertainty. By default, the assessment is reported without semantic rejection.

\paragraph{Video--state consistency.}
The robot visible in a video should agree with the recorded robot state. We project robot geometry into sampled video frames and compare it with masks from SAM~3~\citep{carion2026sam}. Pixel-tolerant overlap, the fraction of low-overlap observations, and evidence coverage support an episode-level assessment. Configurable gripper exclusion and insufficient-evidence policies keep missing evidence separate from measured discrepancies.

\paragraph{Episode similarity.}
Near-duplicate trajectories reduce dataset diversity. We resample state trajectories, combine discrete cosine coefficients with motion statistics, and retrieve neighbors after robust scaling. Greedy selection favors episodes with more valid observations, and an excluded episode must directly match a retained representative. The comparison runs through a state adapter and is not tied to one embodiment.

\subsection{Configurable Filtering}
A filtering decision depends on what a filter computes, what the recorded signals mean, and which checks a given run enables. DFP therefore keeps them in separate YAML files, called the filter, dataset, and run layers. Each layer can be reused without modifying the others.

The filter layer stores algorithmic defaults such as quantiles, thresholds, and margins, and is dataset-agnostic. The dataset layer resolves what varies between collections, including where the data lives, which recorded fields carry states, actions, and camera streams, what physical role each dimension has, and which orientation convention applies. Signals are addressed by name afterward, so a filter refers to \texttt{left\_joint} rather than to a column offset, and a dataset-specific override can retarget a check without editing the algorithm. The run layer composes the pipeline, fixes the executor, and applies any remaining overrides.

Values resolve in a fixed order of algorithm defaults, dataset overrides, run overrides, and command-line arguments, and each layer may set only the keys it declares. A single filter configuration therefore serves several datasets, and adjusting one dataset requires neither copying nor forking the algorithm.

\begin{figure}[!htb]
\begin{tcbraster}[raster columns=2, raster column skip=10pt, raster equal height]
\begin{tcolorbox}[facetcardcolumn, title={\filebadge{fileblue}{DATASET}\hspace{5pt}dataset.yaml}]
\begin{lstlisting}[style=cardcolumn]
# where the data is
root_uri: s3://bucket/ABC-130K

# what recorded fields mean
signals:
  (*\lks{left\_joint}*):
    source_key: states.left_joint.position
    roles: [joint, joint, joint,
            joint, joint, joint]
  left_gripper:
    source_key: states.left_gripper.position
    roles: [gripper]

# this dataset only: retarget one check
filter_overrides:
  (*\lkg{sudden\_change}*):
    inputs: [(*\lks{left\_joint}*), left_gripper]
\end{lstlisting}
\end{tcolorbox}
\begin{tcolorbox}[facetcardcolumn, colbacktitle=filegreen!20, colframe=filegreen!36,
  title={\filebadge{filegreen}{RUN}\hspace{5pt}run.yaml}]
\begin{lstlisting}[style=cardcolumn]
# swap this one line for another dataset
dataset: (*\lkf{../datasets/abc\_130k.yaml}*)

# which checks run, and in what order
pipeline:
  - group: trim
    stages:
      motionless:
        type: MotionlessTrimFilter
        config: (*\lkf{../filters/motionless.yaml}*)
  - group: quality
    stages:
      (*\lkg{sudden\_change}*):
        type: SuddenChangeFilter
        config: (*\lkf{../filters/sudden\_change.yaml}*)
        overrides: {multiplier: 1.25}
\end{lstlisting}
\end{tcolorbox}
\end{tcbraster}
\vspace{0.1em}
\begin{tcolorbox}[facetlegend]
\centering
\keybox{markrefbg}{markref}{reused by reference}\hspace{3pt}%
\keybox{marksignalbg}{marksignal}{signal name}\hspace{3pt}%
\keybox{markstagebg}{markstage}{stage name matched across files}
\end{tcolorbox}
\facetlistingcaption{lst:dfp-user-config}{Both files are fully editable. A dataset swap is one line in the run file; a new signal needs only a name in the dataset file; retuning a threshold for one dataset goes in \texttt{filter\_overrides} and leaves the algorithm untouched. Paths are illustrative.}
\end{figure}

Listing~\ref{lst:dfp-user-config} shows the dataset and run layers. Groups execute in declaration order. Within a group, every stage scores the same input slices independently, and the resulting frame-level decisions are intersected at the end of the group, so a later group sees only the intervals that survived the earlier ones. Group order is therefore part of the filtering semantics, whereas the order of stages within a group is not. Stage and group names must be unique within a run, and unknown fields are rejected rather than silently ignored.

\subsection{Engineering Optimizations}
\paragraph{File-aware data access.}
LeRobot data files may contain multiple episodes, so scheduling per episode would read the same file repeatedly. DFP therefore groups selected episodes by their physical Parquet file, so that a worker loads a file once and evaluates its episodes together. Video-dependent stages additionally cache remote video objects and decoded features to avoid repeated downloads and decoding.

\paragraph{Parallel execution.}
DFP parallelizes at two levels. At the dataset level, multiple datasets run concurrently, larger datasets are scheduled first, and a new dataset starts as soon as any running one finishes. Within each dataset, independent file tasks are distributed across a process pool whose workers initialize storage and filters only once. For video-dependent filtering, a single dataset can alternatively use a device-aware file queue with one worker per device, or a single process in CPU mode. Files are ordered by estimated workload, and a new file is dispatched whenever a worker becomes idle, which accommodates differences in file and episode sizes. Section~\ref{sec:filter-experiments} reports filtering coverage, execution times, and a two-level worker-count scaling comparison.

\FloatBarrier

%% file: sections/annotation_pipeline.tex
\Needspace{5\baselineskip}
\section{Data Annotation}
\label{sec:annotation}

\begin{figure}[!t]
  \centering
  \includegraphics[width=\linewidth]{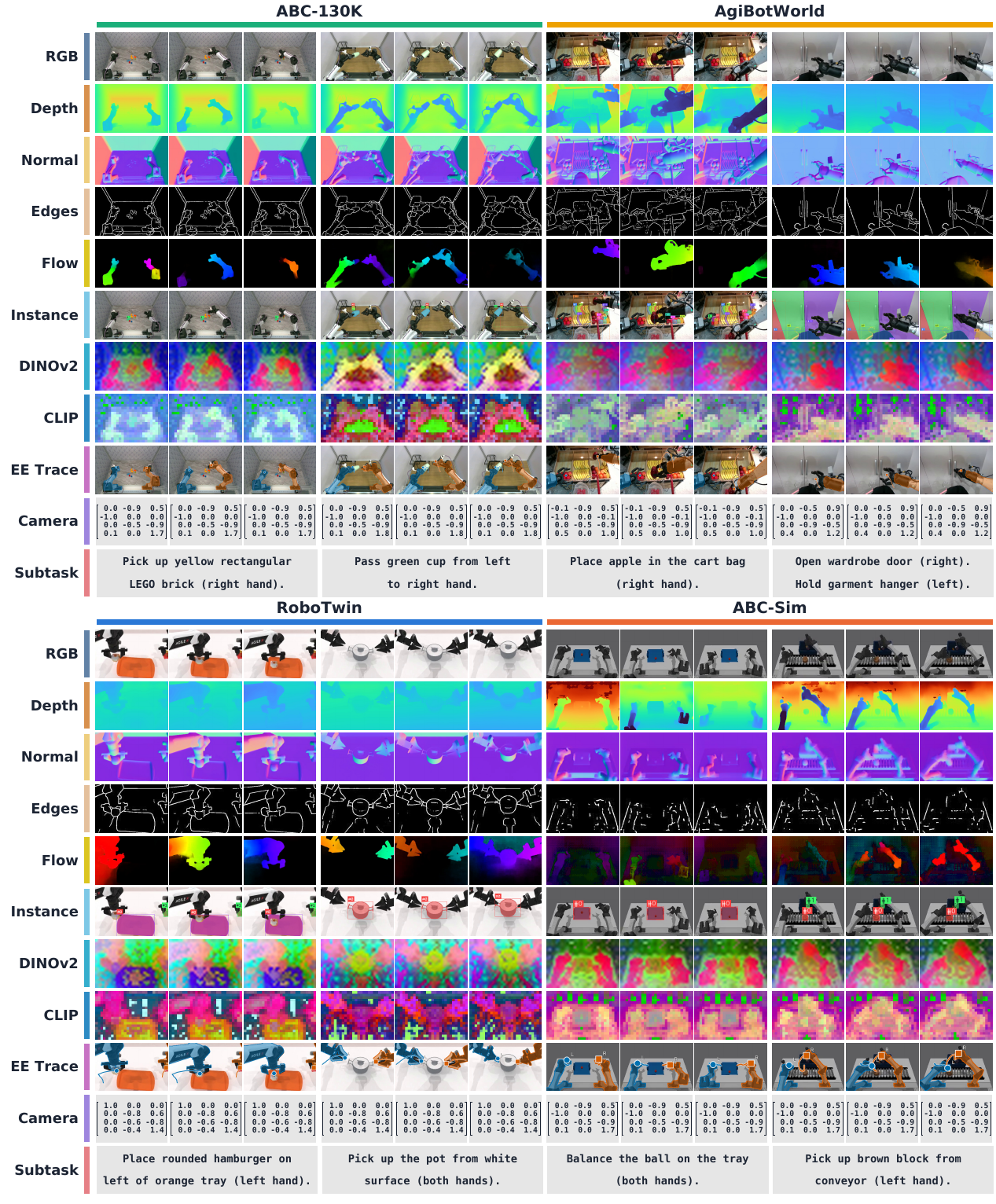}
  \caption{\textbf{Multimodal annotation examples across datasets and tasks.} Each dataset shows two tasks with three sampled frames per task. }
  \label{fig:annotation-preview}
\end{figure}

DAP reads the source recordings and emits ten annotation products. Table~\ref{tab:annotation-products} lists every product with the model or procedure behind it, the granularity at which it is emitted, and the form in which it is stored. Figure~\ref{fig:annotation-preview} shows all ten across four datasets and eight tasks. Because DAP does not consume DFP decisions, it also annotates frames that the exclusion policy later removes. We accept this additional computation to keep the annotation products reusable regardless of the filtering results.

\begin{table}[!t]
  \centering
  \caption{The ten annotation products. Granularity is the unit at which records are produced and stored; a video--camera unit may span several episodes stored in one file. Exact schemas, encodings, and coordinate conventions are given in Appendix~\ref{app:annotation-schema}.}
  \label{tab:annotation-products}
  \reporttabularstyle
  \begin{tabularx}{\linewidth}{@{}L{0.265\linewidth}L{0.27\linewidth}L{0.14\linewidth}Y@{}}
    \toprule
    \textbf{Product} & \textbf{Model or procedure} & \textbf{Granularity} & \textbf{Stored form} \\
    \midrule
    Depth & Depth Anything~3 & video--camera & 12-bit log-quantized HEVC \\
    Surface normals & TransNormal-2 (FLUX.2 base) & video--camera & RGB video \\
    Edges & SAUGE with SAM ViT-B and MatchED & video--camera & Grayscale video \\
    Optical flow & FreeFlow & video--camera & Color video \\
    DINOv2 features & DINOv2 ViT-B/14 and 4M VQ & episode--camera & Arrow features and patch codes \\
    CLIP features & CLIP ViT-B/16 and 4M VQ & episode--camera & Arrow features and patch codes \\
    Instance segmentation and tracking & Qwen3-VL and SAM~3.1 & episode--camera & Arrow boxes and mask RLE \\
    Subtasks and keyframes & FLORA TempSeg and Captioner & episode--camera & Arrow interval table \\
    Camera pose & Silhouette fitting & episode or frame & 16-float transforms \\
    End-effector trace & Kinematics and projection & episode & Per-arm 2D and 3D records \\
    \bottomrule
  \end{tabularx}
\end{table}

\Needspace{3\baselineskip}
\paragraph{Why these annotations.}
Manipulation policies need to know where interaction can occur, what is moving, which object is involved, and when the next phase of the task begins. The ten annotation products cover these needs in groups. Depth, surface normals, and edges describe scene layout and contact geometry. Optical flow shows what moves, and instance masks and tracks show which object is involved. Subtask text and keyframes mark the phase of the task. DINOv2 and CLIP features add learned visual representations, while camera poses and end-effector traces relate the images to robot geometry.

Most uses of such signals in recent work require them to be aligned with the source data, with dense targets matched to source pixels and time steps, subtask labels matched to the corresponding actions, and geometric targets expressed in a known coordinate frame. DAP stores its products in source coordinates, so they preserve these correspondences and can serve as prediction targets, conditioning inputs, or intermediate supervision. Appendix~\ref{app:annotation-literature} lists representative examples, and Section~\ref{sec:results} evaluates several of the products as auxiliary supervision under a shared policy setup.

\subsection{Annotators}
\label{sec:annotation-nodes}
Each annotator in DAP generates one or more products. All annotators follow the same contract in four steps. They select the source observations they need, adapt them to the input their model expects, run inference, and map the result back to original episode, camera, and frame indices in a declared storage form. This contract lets the ten products, which come from different models and codebases, be joined downstream without extra alignment, and it keeps each annotator small enough to replace. Product-specific capability boundaries are summarized in Appendix~\ref{app:annotation-boundaries}.

\paragraph{Depth.}
Depth Anything~3~\citep{lin2025depth} predicts depth in overlapping 32-frame windows with four frames of overlap. Neighboring predictions are brought onto a common scale using the frames they share, blended across those frames, and restored to source resolution, so window boundaries do not appear as discontinuities in the stored video.

\paragraph{Surface normals.}
TransNormal-2~\citep{li2026transnormal2}, instantiated on a FLUX.2 base~\citep{blackforest2025flux2}, estimates a normal map for each observation. We normalize the predicted directions and orient them toward the camera along its viewing rays under the OpenCV convention.

\paragraph{Edges.}
Structural contours are obtained from SAUGE~\citep{liufu2025sauge} with a SAM ViT-B backbone~\citep{kirillov2023sam} and a MatchED head~\citep{cetinkaya2026matched}. We threshold the predictions at 0.4 by default and store them at source dimensions and in source frame order.

\paragraph{Optical flow.}
FreeFlow~\citep{bargatin2026freeflow} predicts forward displacement between adjacent frames within an episode and produces no correspondence across episode boundaries. Predictions are computed at a fixed network resolution and rescaled to source-image pixels. A zero-flow sentinel at each episode start makes resets visible rather than mistaken for stillness.

\paragraph{DINOv2 features.}
Observations are sampled at two frames per second by default. DINOv2 ViT-B/14~\citep{oquab2024dinov2} produces a global feature. A 4M vector-quantized tokenizer~\citep{mizrahi2023fourm,bachmann2024fourm21} encodes local features on a fixed patch grid using an 8,192-entry codebook. Sampling times and the aspect-preserving, letterboxed image transformation are stored with the codes, because a representation that cannot be traced back to a specific resized crop is hard to use as a training target.

\paragraph{CLIP features.}
The CLIP ViT-B/16 visual encoder~\citep{radford2021clip} supplies projected global features and 4M local codes on its native patch grid, with the same sampling and source correspondence as DINOv2. This annotator extracts visual features only and does not run the text tower or produce descriptions or image--text similarity scores.

\paragraph{Instance segmentation and tracking.}
Qwen3-VL~\citep{bai2025qwen3vl} proposes an object inventory from up to twelve sampled frames, and SAM~3.1~\citep{carion2026sam,meta2026sam31} segments and tracks the listed objects, producing masks, boxes, categories, and track identities. Track identities are local to an episode and camera. In multi-view runs, cameras can share one inventory while keeping camera-local tracks. Cross-camera re-identification is provided as a separate derived namespace and never overwrites native identities.

\paragraph{Subtasks and keyframes.}
FLORA TempSeg and Captioner~\citep{leng2026flora} produce temporal segments with language descriptions. We resolve overlaps between segments, merge intervals that are too short to describe, align the available camera views by source time, and map the result back to original frame indices. This yields a half-open interval view that covers each episode without gaps. The same annotator also emits native keyframes, which keep the model's own temporal boundaries and mark when each manipulation phase begins or ends, something a coarse subtask interval does not resolve. Consumers that need language-aligned supervision take the merged subtasks, and those that need explicit phase boundaries take the keyframes. Both are addressed by the same source frame indices.

\begin{figure}[!t]
\begin{tcbraster}[raster columns=2, raster column skip=10pt, raster equal height]
\begin{tcolorbox}[facetcardcolumn, title={\filebadge{fileblue}{DATASET}\hspace{5pt}dataset.yaml}]
\begin{lstlisting}[style=cardcolumn]
# what to read
schema_version: 1
name: robot_data
format: lerobot_v3
source:
  root_uri: s3://bucket/datasets
  scan_uri: s3://bucket/datasets/task
selection: {cameras: all}

# which nodes to run
nodes:
  - {id: (*\lkn{optical\_flow}*),
     config: ../nodes/optical_flow.yaml}
  - {id: (*\lkn{dinov2}*),
     config: ../nodes/dinov2.yaml}
\end{lstlisting}
\end{tcolorbox}
\begin{tcolorbox}[facetcardcolumn, colbacktitle=filegreen!20, colframe=filegreen!36,
  title={\filebadge{filegreen}{RUN}\hspace{5pt}run.yaml\hspace{6pt}\filebadge{filegreen}{ENV}\hspace{5pt}environment.yaml}]
\begin{lstlisting}[style=cardcolumn]
# run.yaml: link files and bound admission
dataset: (*\lkf{../datasets/dataset.yaml}*)
environment: (*\lkf{../environments/cluster.yaml}*)
execution:
  max_in_flight: (*\lkn{2}*)
  max_parallel_nodes: (*\lkn{2}*)

# environment.yaml: runtime paths and assets
runtimes:
  (*\lkn{diffusion}*):
    python: /opt/envs/diffusion
    assets: /ckpt/wan-vae
  (*\lkn{features}*):
    python: /opt/envs/features
    assets: /ckpt/dinov2
\end{lstlisting}
\end{tcolorbox}
\end{tcbraster}
\vspace{0.1em}
\begin{tcolorbox}[facetlegend]
\centering
\keybox{markrefbg}{markref}{reused by reference}\hspace{3pt}%
\keybox{marknodebg}{marknode}{user-selectable node or limit}
\end{tcolorbox}
\facetlistingcaption{lst:dap-user-config}{Enabling an annotation node is one list entry in the dataset file. Its interpreter and model assets are declared once against a runtime, and its concurrency is bounded in the run file, so conflicting dependencies never share an environment. Paths are illustrative.}
\end{figure}

\paragraph{Camera pose.}
The calibration annotator estimates camera-to-reference transforms for cameras without recorded extrinsics. Given a kinematic model of the robot and a view in which the robot is visible, it segments the robot with SAM~3.1, renders the corresponding silhouettes with nvdiffrast, and searches over admissible camera placements for an initial pose. The pose is then refined by minimizing a differentiable silhouette-consistency objective, using components derived from EasyHeC~\citep{chen2023easyhec,laine2020nvdiffrast}. Fit quality is scored by silhouette overlap on held-out frames that do not participate in the optimization. A static camera yields a single transform, whereas a camera moving with the robot is estimated per frame.

\paragraph{End-effector trace.}
The same annotator associates each camera with end-effector trajectories. For each arm, 3D positions come either from forward kinematics through configured grasp sites on the robot model or directly from the source records when the dataset provides them. Camera intrinsics, extrinsics, and the applicable distortion model map these positions to source pixels, yielding per-frame 2D centroids and 3D positions in meters with validity flags. A centroid inside the image bounds is not necessarily unoccluded, and projection diagnostics alone do not constitute an accepted fit.

\subsection{Configurable Annotation}
\label{sec:annotation-config}
DAP splits the configuration of an annotation job into four layers, one per independently varying concern, each stored as a separate YAML file. The dataset layer fixes the source location, the camera and episode selection, and the list of annotators to run. The annotator layer holds one annotator's parameters together with its per-worker resource request. The environment layer binds a runtime name to an interpreter and a directory of model assets, which isolates incompatible dependencies. The run layer links the others and bounds concurrency. As a result, changing a checkpoint, retuning an annotator, or enabling it on a new dataset each touches a single file rather than the whole job.

Listing~\ref{lst:dap-user-config} shows the layers in use. Enabling a product takes one entry in the \texttt{nodes} list of the dataset file. Its interpreter and weights are declared once against a runtime, so two annotators with incompatible dependencies can run in the same job without sharing an environment. The run layer caps the total number of in-flight tasks; each annotator sets a separate limit per worker.

The same layering limits the scope of extensions. Swapping the checkpoint behind an annotator changes one of its parameters or a runtime asset and nothing else. A new annotator for an existing product supplies the model input and output adaptation and the emitted records under the same contract as in Section~\ref{sec:annotation-nodes}, while dataset access, scheduling, source alignment, publication, and recovery are reused unchanged. A new product additionally fixes how its records are addressed by source frame and how they are encoded. Overrides can customize registered annotators but cannot introduce unregistered ones, which keeps a published plan reproducible.

\subsection{Engineering Optimizations}
\label{sec:annotation-engineering}
\paragraph{Matching task granularity to storage.}
Many episodes can share one video file. For dense video products, a file task groups episodes from the same source video and camera to share reads and decoding. An episode task instead processes one episode and camera, exposing independent work units. Both modes preserve source frame coordinates and episode boundaries. Products that operate at episode scope use episode--camera or episode tasks.

\paragraph{Overlapping preparation with inference.}
Serial execution leaves the GPU idle while the next task's input is being read or a finished result is being written. For episode tasks, a per-worker admission limit lets input preparation and output writing overlap with another task's inference. Model calls remain serialized within that worker, and the limit does not change tensor batch size. A worker admits at most one file task at a time.

\FloatBarrier

%% file: sections/experiments.tex
\section{Experiments}
\label{sec:experiments}

We evaluate \ours at three levels: what the pipelines produce, how efficiently they execute, and how their outputs support downstream learning. The filtering evaluation reports per-check and deduplicated coverage on four datasets together with two-level parallel scaling; the annotation evaluation sweeps in-flight limits for eight nodes on four datasets and reports Camera Pose + EE Trace timings separately; and the policy study compares eight auxiliary annotation recipes in clean and randomized closed-loop settings. Throughout, annotation nodes use their short names (Depth, Normal, Edge, Optical Flow, DINOv2, CLIP, Instance, Subtask, Camera Pose + EE Trace), which Table~\ref{tab:annotation-products} maps to the full product names.

\subsection{Filtering Coverage and Execution}
\label{sec:filter-experiments}
\paragraph{Filtering results.}
We evaluate five trajectory-quality checks across ABC-130K~\citep{allshire2026abc}, AgiBotWorld~\citep{world2025agibot}, RoboTwin~\citep{Mu_2025_CVPR,chen2025robotwin}, and ABC-Sim~\citep{allshire2026abc}: Motionless Trim (Mot.), Sudden Change (Sud.), Extreme Value (Ext.), Trend Alignment (Trend), and FK Consistency (FK). Table~\ref{tab:filter-counts} covers the five checks computed from recorded states and actions; the remaining five filters rely on video or vision--language models, or target data conditions outside these four corpora, such as near-duplicate episodes and handheld prefixes (Section~\ref{sec:data-curation}).

\begin{table}[!t]
  \centering
  \caption{Filtering results across four robot datasets. Each check reports the fraction of frames it flags; Total is the deduplicated fraction flagged by at least one check, and the Retained Data columns report durations and frame counts after exclusion. Runtime is end-to-end wall-clock time of the full run.}
  \label{tab:filter-counts}
  \reporttabularstyle
  \begin{tabular*}{\linewidth}{@{\extracolsep{\fill}}lrrrrrrrrrrr@{}}
    \toprule
    & \multicolumn{2}{c}{\textbf{Source Data}} & \multicolumn{6}{c}{\textbf{Filtering Rate (\%)}} & \multicolumn{2}{c}{\textbf{Retained Data}} & \\
    \cmidrule(lr){2-3}\cmidrule(lr){4-9}\cmidrule(lr){10-11}
    \textbf{Dataset} & \textbf{Time} & \textbf{Frames} & \textbf{Mot.} & \textbf{Sud.} & \textbf{Ext.} & \textbf{Trend} & \textbf{FK} & \textbf{Total} & \textbf{Time} & \textbf{Frames} & \textbf{Runtime} \\
    \midrule
    ABC-130K & 3,586 h & 387.33M & 0.73 & 0.03 & 5.68 & 17.12 & 0.00 & \textbf{22.46} & 2,781 h & 300.32M & 2h 59m \\
    AgiBotWorld & 2,622 h & 283.15M & 8.04 & 0.01 & 4.31 & 0.00 & 1.75 & \textbf{13.65} & 2,264 h & 244.50M & 3h 12m \\
    RoboTwin & 112 h & 6.08M & 8.41 & 0.01 & 2.47 & 0.00 & -- & \textbf{10.69} & 100 h & 5.43M & 11m \\
    ABC-Sim & 413 h & 44.55M & 5.98 & 0.05 & 4.71 & 0.37 & 0.00 & \textbf{11.04} & 367 h & 39.63M & 1h 37m \\
    \bottomrule
  \end{tabular*}
\end{table}
As shown in Table~\ref{tab:filter-counts}, these checks filter more than 10\% of frames in each dataset after deduplication. DFP also processes large-scale data efficiently: filtering 3,586 hours of ABC-130K trajectories takes approximately 3 hours on a machine with 32 CPUs and 256~GB of memory.

\paragraph{Parallel execution.}
To examine how DFP scales with concurrency, we process 6,400 episodes from 32 ABC-130K tasks while varying the number of concurrent tasks and the number of processes per task. All configurations produce identical filtering results. As shown in Figure~\ref{fig:filter-scaling}, increasing concurrency from one task with one process to eight tasks with four processes reduces execution time from 1,948.8 to 115.9 seconds, achieving a 16.8$\times$ speedup. Execution time excludes data preparation, queueing, and S3 uploads.

\subsection{Annotation Efficiency}
\label{sec:annotation-experiments}
\label{sec:annotation-efficiency}

\paragraph{Experimental setup.}
We vary the per-worker in-flight limit for eight nodes: Depth, Normal, Edge, Instance, Optical Flow, DINOv2, CLIP, and Subtask. Table~\ref{tab:efficiency-setup} lists the workloads and resources. Video nodes require episode-level scheduling when the per-worker limit exceeds one (Section~\ref{sec:annotation-engineering}). We do not report the scheduling mode for the limit-one video runs. The timing ratios therefore compare measured configurations without isolating the effects of overlap and file grouping.

\Needspace{3\baselineskip}
\paragraph{Results.}
CLIP reaches the largest measured speedup, $3.43\times$ on AgiBotWorld. Optical Flow reaches $2.24\times$ on ABC-130K and $2.35\times$ on AgiBotWorld (Table~\ref{tab:efficiency-speedup}, Figure~\ref{fig:efficiency-dumbbell}). Baseline GPU utilization stays below 50\% for CLIP, Optical Flow, and Subtask across the four datasets. DINOv2 ranges from 29\% to 73\%. Edge and Normal reach at most $1.05\times$ and $1.09\times$, respectively. GPU utilization is averaged over the end-to-end run, including startup and model initialization. Per-second GPU activity timelines for every configuration are shown in Figures~\ref{fig:annotation-overlap-abc-sim}, \ref{fig:annotation-overlap-robotwin}, \ref{fig:annotation-overlap-abc-130k}, and~\ref{fig:annotation-overlap-agibotworld} (Appendix~\ref{app:annotation-efficiency}). Each (node, limit) configuration was measured once, so run-to-run variance is not characterized. These measurements characterize scaling on our reference stack, not against external annotation systems.

\subsection{Downstream Policy Evaluation}

\input{sections/experimental_setup}
\FloatBarrier

%% file: sections/experimental_setup.tex
\label{sec:setup}

\subsubsection{Setup}
\label{sec:training-setting}
We evaluate selected annotation targets as training-time interventions by comparing a shared \FastWAM\ baseline $B$ with auxiliary variants $B{+}X$. Eight of the ten products serve as auxiliary targets; instance segmentation and tracking and camera pose are excluded because their trainer-side integration is not yet complete. All policies are trained offline on the same clean RoboTwin split~\citep{Mu_2025_CVPR,chen2025robotwin} and share the primary-model initialization and losses, nominal optimization budget, checkpoint-selection rule, and deployment interface. The training corpus is converted directly from the simulation source and does not pass through DFP, so this study isolates the effect of annotation targets rather than of filtering. Each auxiliary variant adds a target-specific objective, loss weight, and head or adapter. Table~\ref{tab:training-contract} summarizes the shared recipe.

\begin{figure}[!t]
  \begin{minipage}[t]{0.485\linewidth}
    \vspace{0pt}
    \centering
    \includegraphics[width=\linewidth]{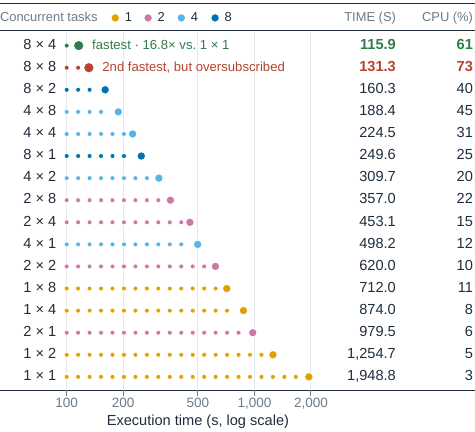}
    \captionsetup{justification=raggedright,singlelinecheck=false}
    \caption{DFP scaling on 6,400 ABC-130K episodes (tasks $\times$ processes per task). The fastest run (green) uses $8\times4$. See Table~\ref{tab:filter-worker-scaling} for the full sweep.}
    \label{fig:filter-scaling}
  \end{minipage}\hfill
  \begin{minipage}[t]{0.485\linewidth}
    \vspace{0pt}
    \centering
    \captionsetup{type=table,justification=raggedright,singlelinecheck=false}
    \caption{DAP efficiency-study workloads. Video duration is summed across the selected views.}
    \label{tab:efficiency-setup}
    \reporttabularstyle
    \scriptsize
    \setlength{\tabcolsep}{2pt}
    \renewcommand{\arraystretch}{1.30}
    \begin{tabularx}{\linewidth}{@{}lrYrr@{}}
      \toprule
      \textbf{Dataset} & \textbf{Episodes} & \textbf{Camera views} & \textbf{Tasks}$^{\mathrm{a}}$ & \textbf{\shortstack[r]{Video\\duration}} \\
      \midrule
      RoboTwin & 30 & High + two wrists & 90 / 30 & 14 min 22 s \\
      ABC-Sim & 30 & All three views & 90 / 30 & 37 min 40 s \\
      ABC-130K & 24 & Top + two wrists ($640\times480$) & 72 / 24 & 2 h 32 min \\
      AgiBotWorld & 24 & Head + two wrists \mbox{(no fisheye)} & 72 / 24 & 48 min 04 s \\
      \bottomrule
    \end{tabularx}
    \par\smallskip
    \raggedright
    \textsuperscript{a}\,Camera-level / Subtask. One worker per node uses 16 CPU cores, 256 GB memory, and one A100 80 GB GPU. Subtask uses two GPUs (utilization averaged). Camera Pose + EE Trace uses 128 GiB memory.
    \par\medskip
    {\small For each node in the sweep, we vary the maximum number of in-flight tasks over \{1, 2, 4, 8\}. Camera Pose + EE Trace was measured in separate runs. The per-node summaries in Appendix~\ref{app:annotation-efficiency} (Figures~\ref{fig:annotation-overlap-abc-sim}, \ref{fig:annotation-overlap-robotwin}, \ref{fig:annotation-overlap-abc-130k}, and~\ref{fig:annotation-overlap-agibotworld}) report completed runs, many of which did not meet the node quality threshold.\par}
  \end{minipage}
\end{figure}
\begin{figure}[!t]
  \begin{minipage}[t]{0.485\linewidth}
    \vspace{0pt}
    \centering
    \includegraphics[width=\linewidth]{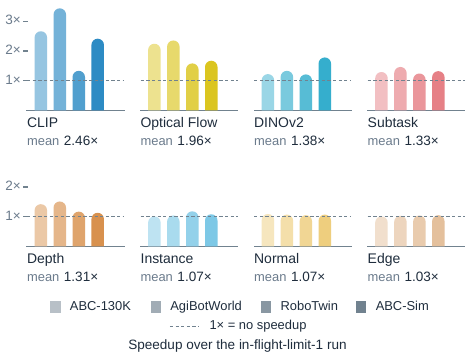}
    \captionsetup{justification=raggedright,singlelinecheck=false}
    \caption{Best speedup of each DAP node on the four datasets relative to its in-flight-limit-1 run.}
    \label{fig:efficiency-dumbbell}
  \end{minipage}\hfill
  \begin{minipage}[t]{0.485\linewidth}
    \vspace{0pt}
    \centering
    \captionsetup{type=table,justification=raggedright,singlelinecheck=false}
    \caption{Best speedup per DAP node and dataset. Speedup divides runtime at in-flight limit 1 by the fastest runtime at limits 2--8. GPU utilization ranges are at limit 1. Outputs are identical across limits. Bold marks the largest speedup in each column.}
    \label{tab:efficiency-speedup}
    \reporttabularstyle
    \scriptsize
    \setlength{\tabcolsep}{1.8pt}
    \renewcommand{\arraystretch}{1.28}
    \begin{tabular*}{\linewidth}{@{\extracolsep{\fill}}lrrrrrr@{}}
      \toprule
      \textbf{Node} & \textbf{\shortstack[r]{ABC-\\130K}} & \textbf{\shortstack[r]{AgiBot\\World}} & \textbf{\shortstack[r]{Robo\\Twin}} & \textbf{\shortstack[r]{ABC-\\Sim}} & \textbf{Mean} & \textbf{\shortstack[r]{GPU\\(\%)}} \\
      \midrule
      CLIP & \textbf{2.66} & \textbf{3.43} & 1.33 & \textbf{2.41} & \textbf{2.46} & 3--18 \\
      Optical Flow & 2.24 & 2.35 & \textbf{1.58} & 1.67 & 1.96 & 35--48 \\
      DINOv2 & 1.22 & 1.33 & 1.21 & 1.78 & 1.38 & 29--73 \\
      Subtask & 1.29 & 1.46 & 1.24 & 1.32 & 1.33 & 15--29 \\
      Depth & 1.42 & 1.51 & 1.17 & 1.13 & 1.31 & 56--75 \\
      Instance & 1.01 & 1.04 & 1.18 & 1.08 & 1.07 & 69--77 \\
      Normal & 1.09 & 1.07 & 1.05 & 1.07 & 1.07 & 64--86 \\
      Edge & 1.01 & 1.03 & 1.04 & 1.05 & 1.03 & 85--96 \\
      \bottomrule
    \end{tabular*}
  \end{minipage}
\end{figure}

\begin{table}[!t]
  \centering
  \caption{Shared training configuration for all policy-learning variants.}
  \label{tab:training-contract}
  \reporttabularstyle
  \begin{tabularx}{\linewidth}{@{}>{\raggedright\arraybackslash}p{0.22\linewidth}Y@{}}
    \toprule
    \textbf{Item} & \textbf{Setting} \\
    \midrule
    Training data & Clean RoboTwin; 50 tasks $\times$ 50 episodes \\
    Visual / language input & Head and wrist RGB on a fixed $384\times320$ canvas; primary task instruction \\
    State / action & 14-dimensional dual-arm qpos / qpos, normalized with global clean-only statistics \\
    Temporal sample & 9 video frames at stride 4; 32-action chunks \\
    Model & Wan2.2-TI2V-5B video expert / 1024-hidden ActionDiT \\
    Optimization & AdamW~\citep{loshchilov2019adamw}; learning rate $10^{-4}$; weight decay $0.01$; 5\% warmup and cosine decay; gradient clipping 1.0 \\
    Batch / precision & 16 per worker, global batch 512; BF16 with FSDP2 \\
    Budget / selection & 5 epochs (5,360 updates); final checkpoint; seed 42 \\
    Hardware & 4 nodes $\times$ 8 A100 80\,GB GPUs; 32 workers \\
    \bottomrule
  \end{tabularx}
\end{table}

The baseline combines a Wan2.2 video expert with an ActionDiT backbone \citep{yuan2026fastwam,wan2025wan}. Every auxiliary variant retains both primary losses and adds one target-specific term:
\begin{equation}
  \mathcal{L}_{B}=\mathcal{L}_{\mathrm{video}}+\mathcal{L}_{\mathrm{action}},
  \qquad
  \mathcal{L}_{B+X}=\mathcal{L}_{B}+\lambda_X\mathcal{L}_{X}.
  \label{eq:n-plus-one}
\end{equation}
Future frames and actions are supervision targets during offline training, never deployment inputs.

Table~\ref{tab:auxiliary-arm-config} specifies the added objective and trainer-side target for each variant. All target-fitted statistics, including the PCA projections, are derived from clean training data only. Loss weights $\lambda_X$ are fixed within each recipe; they are not directly comparable across target types.

\begin{table}[!t]
  \centering
  \caption{Auxiliary-supervision recipes for the RoboTwin $B{+}X$ variants. Each variant retains the shared video and action losses and adds the weighted term $\lambda_X\mathcal{L}_X$ of \Cref{eq:n-plus-one}. Parenthetical dimensions describe the trainer-side targets, not the raw annotation storage. Variants are ordered by C2C success rate (\Cref{tab:policy-results}).}
  \label{tab:auxiliary-arm-config}
  \reporttabularstyle
  \begin{tabularx}{0.8\linewidth}{@{}L{0.17\linewidth}L{0.26\linewidth}Y@{}}
    \toprule
    \textbf{Auxiliary target $X$} & \textbf{Added objective $\mathcal{L}_X$} & \textbf{Trainer-side target} \\
    \midrule
    Optical flow & Video-latent denoising & Wan VAE latents (48 channels) \\
    Depth & Video-latent denoising & Wan VAE latents (48 channels) \\
    Edge & Video-latent denoising & Wan VAE latents (48 channels) \\
    DINOv2 & Patch-feature regression & PCA patch features (16 channels) \\
    Surface normal & Video-latent denoising & Wan VAE latents (48 channels) \\
    EE trace & Masked 3D position regression & Dual-arm world $xyz$ (6 values) \\
    Subtask & Action-step semantic regression & UMT5 features (4096-D)~\citep{chung2023unimax} \\
    CLIP & Patch-feature regression & PCA patch features (16 channels) \\
    \bottomrule
  \end{tabularx}
\end{table}

All variants share the same primary-model initialization, with zero-initialized auxiliary heads or adapters. Training-only components are removed during deployment export, so every policy uses the same RGB, qpos, and instruction inputs without an online annotator (Appendix~\ref{app:checkpoint}). Optical flow and edge use numerical-recovery settings---FP32 gradient reduction and limited skips of non-finite steps---so their results are recipe-level comparisons rather than strictly optimization-identical interventions.\looseness=-1

\paragraph{Evaluation protocol.}
\label{sec:evaluation}
We evaluate the final checkpoint of each variant in two closed-loop settings: \textbf{clean-to-clean (C2C)} uses \texttt{demo\_clean} scenes and seen instructions for in-domain evaluation, whereas \textbf{clean-to-randomized (C2R)} uses \texttt{demo\_randomized} scenes and unseen instructions for scene and language generalization. Both settings use the same clean-trained policies, and their scores are reported separately. Every variant completes 100 policy episodes per task and setting, giving 5,000 episodes across 50 tasks, and all variants are evaluated on the same scenes and instructions.


For variant $a$ and task $j$, let $s_{a,j}$ and $n_{a,j}$ denote successful and completed episodes. The primary score equally weights all 50 tasks:
\begin{equation}
  \SR_{a,j}=\frac{s_{a,j}}{n_{a,j}},
  \qquad
  \SR^{\mathrm{macro}}_a=\frac{1}{50}\sum_{j=1}^{50}\SR_{a,j},
  \qquad
  \Delta^{\mathrm{desc}}(X)=\SR^{\mathrm{macro}}_{B+X}-\SR^{\mathrm{macro}}_{B}.
  \label{eq:macro-sr}
\end{equation}
With 100 completed episodes for every task, macro and pooled micro success rates coincide; we report the macro value to make equal task weighting explicit.

\subsubsection{Results}
\label{sec:results}
\begin{figure}[!t]
  \begin{minipage}[t]{0.485\linewidth}
    \vspace{0pt}
    \centering
    \captionsetup{type=table,justification=raggedright,singlelinecheck=false}
    \caption{Closed-loop task-macro success rates (SR, \%) and descriptive differences from baseline ($\Delta^{\mathrm{desc}}$, percentage points). Every variant completes 100 episodes per task in both settings.}
    \label{tab:policy-results}
    \reporttabularstyle
    \scriptsize
    \setlength{\tabcolsep}{3pt}
    \renewcommand{\arraystretch}{1.28}
    \begin{tabular*}{\linewidth}{@{\extracolsep{\fill}}lrrrr@{}}
      \toprule
      & \multicolumn{2}{c}{\textbf{C2C}} & \multicolumn{2}{c}{\textbf{C2R}} \\
      \cmidrule(lr){2-3}\cmidrule(lr){4-5}
      \textbf{Variant} & \textbf{SR} & $\boldsymbol{\Delta^{\mathrm{desc}}}$ & \textbf{SR} & $\boldsymbol{\Delta^{\mathrm{desc}}}$ \\
      \midrule
      $B$ (baseline)  & 70.56 & ref. & 4.24 & ref. \\
      $B{+}$optical flow & 73.08 & +2.52 & 5.32 & +1.08 \\
      $B{+}$depth & 73.08 & +2.52 & 4.46 & +0.22 \\
      $B{+}$edge & 72.68 & +2.12 & 4.90 & +0.66 \\
      $B{+}$DINOv2 & 71.84 & +1.28 & 4.08 & $-0.16$ \\
      $B{+}$normal & 71.50 & +0.94 & 4.72 & +0.48 \\
      $B{+}$EE trace & 71.42 & +0.86 & 3.92 & $-0.32$ \\
      $B{+}$subtask semantics & 71.34 & +0.78 & 3.70 & $-0.54$ \\
      $B{+}$CLIP & 70.54 & $-0.02$ & 4.00 & $-0.24$ \\
      \bottomrule
    \end{tabular*}
  \end{minipage}\hfill
  \begin{minipage}[t]{0.485\linewidth}
    \vspace{0pt}
    \centering
    \includegraphics[width=\linewidth]{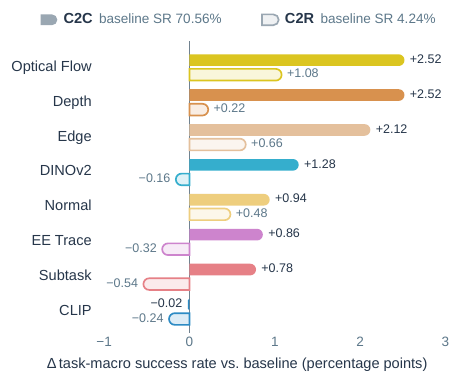}
    \captionsetup{justification=raggedright,singlelinecheck=false}
    \caption{Task-macro success-rate differences from the baseline variant under C2C and C2R.}
    \label{fig:delta-bars}
  \end{minipage}
\end{figure}

Table~\ref{tab:policy-results} and \Cref{fig:delta-bars} compare final task-macro success rates for each auxiliary variant with the shared baseline in both evaluation settings. \Cref{app:result-visualizations} further provides C2C results by task family and compares per-task differences in both settings.

The four dense video-latent geometry and motion recipes---depth, surface normal, edge, and optical flow---show positive descriptive differences in both C2C and C2R. DINOv2, EE trace, and subtask semantics instead change sign: their differences are positive in C2C and negative in C2R. CLIP is below baseline in both settings, with a near-zero negative difference in C2C and a small negative difference in C2R. Success rates remain low for every variant under C2R, indicating that these auxiliary recipes do not resolve the combined scene and language shift.

This observed pattern motivates further study of dense geometry and motion targets, but does not establish a general modality ranking or explain the underlying mechanism. The comparisons also combine annotation quality with target construction and optimization: positive policy differences do not certify per-frame annotation correctness, and negative differences do not by themselves invalidate an annotation product. Each variant is a single training run, so differences of a few tenths of a percentage point should not be over-interpreted, and multi-seed replication across datasets and policy architectures remains necessary.
\FloatBarrier

%% file: sections/conclusion.tex
\section{Conclusion}
\label{sec:conclusion}

We presented \ours, a toolkit that splits robot data preparation into two independent pipelines over unchanged LeRobot v3 recordings. DFP applies ten filters and records the exclusion intervals together with their evidence, while DAP produces ten annotation products at their native granularity. Every output stays anchored to the original episode, camera, and frame coordinates, so filtering results and annotations can be updated, reused, and composed into training views without rebuilding the dataset. Layered YAML configuration and isolated model runtimes make it straightforward to adapt \ours to new datasets, models, and custom annotators.

The experiments show that this design is practical at scale. Five state- and action-based checks flag 10.7--22.5\% of frames across four datasets, and DFP filters 3,586 hours of ABC-130K in about three hours, with a $16.8\times$ speedup from two-level parallelism on 6,400 episodes. In DAP, overlapping preparation with inference speeds up individual annotators by up to $3.43\times$ (CLIP on AgiBotWorld), whereas GPU-bound nodes such as Edge and Normal gain little. In an exploratory RoboTwin study, depth, surface-normal, edge, and optical-flow targets all raised success over the baseline in both the clean and randomized settings, and the other four targets did not do so consistently.

The policy study is exploratory, and the filtering and efficiency measurements characterize coverage and execution time rather than downstream benefit. Future work will extend \ours with annotation-quality evaluation, multi-seed policy studies across datasets and architectures, and a closer look at how filtering affects downstream learning. We release the code, data, and configurations, and hope that the source-alignment contracts make it easy for the community to contribute new filters, annotators, and training recipes.

%% file: sections/appendix.tex
\clearpage
\section{Additional Closed-Loop Policy Results}
\label{app:result-visualizations}

This appendix complements \Cref{tab:policy-results} with results by task and task family. For these views, the 50 evaluation tasks are grouped into seven families by their dominant skill requirement: pick and move (8 tasks), place and relocate (21 tasks), stack and rank (6 tasks), articulated controls such as alarm clocks, laptops, and staplers (6 tasks), handover and hanging (3 tasks), tool use and inspection (3 tasks), and shake or rotate (3 tasks). Family scores average member tasks with equal weight; the three-task families summarize fewer tasks and should not be interpreted as precise family-level effects.

\begin{figure}[!ht]
  \centering
  \includegraphics[width=\linewidth]{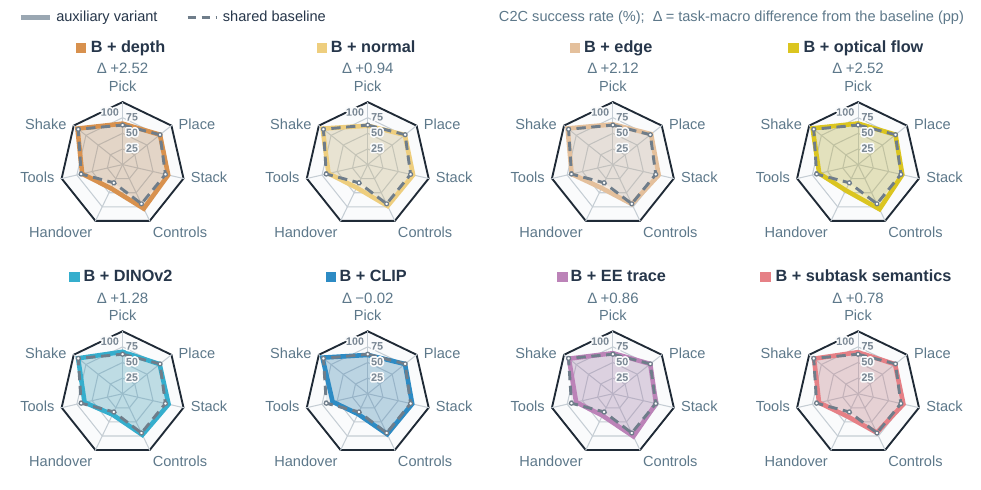}
  \caption{C2C success rate by task family for each auxiliary annotation variant (solid outline in the color of its annotation product) against the shared baseline (gray dashed). Each panel title gives the task-macro descriptive difference $\Delta^{\mathrm{desc}}$ in percentage points (cf.\ \cref{eq:macro-sr}). Vertices are the seven task families; family means weight member tasks equally.}
  \label{fig:radar-family-c2c}
\end{figure}

\begin{figure}[!t]
  \centering
  \includegraphics[width=\linewidth,height=0.84\textheight,keepaspectratio]{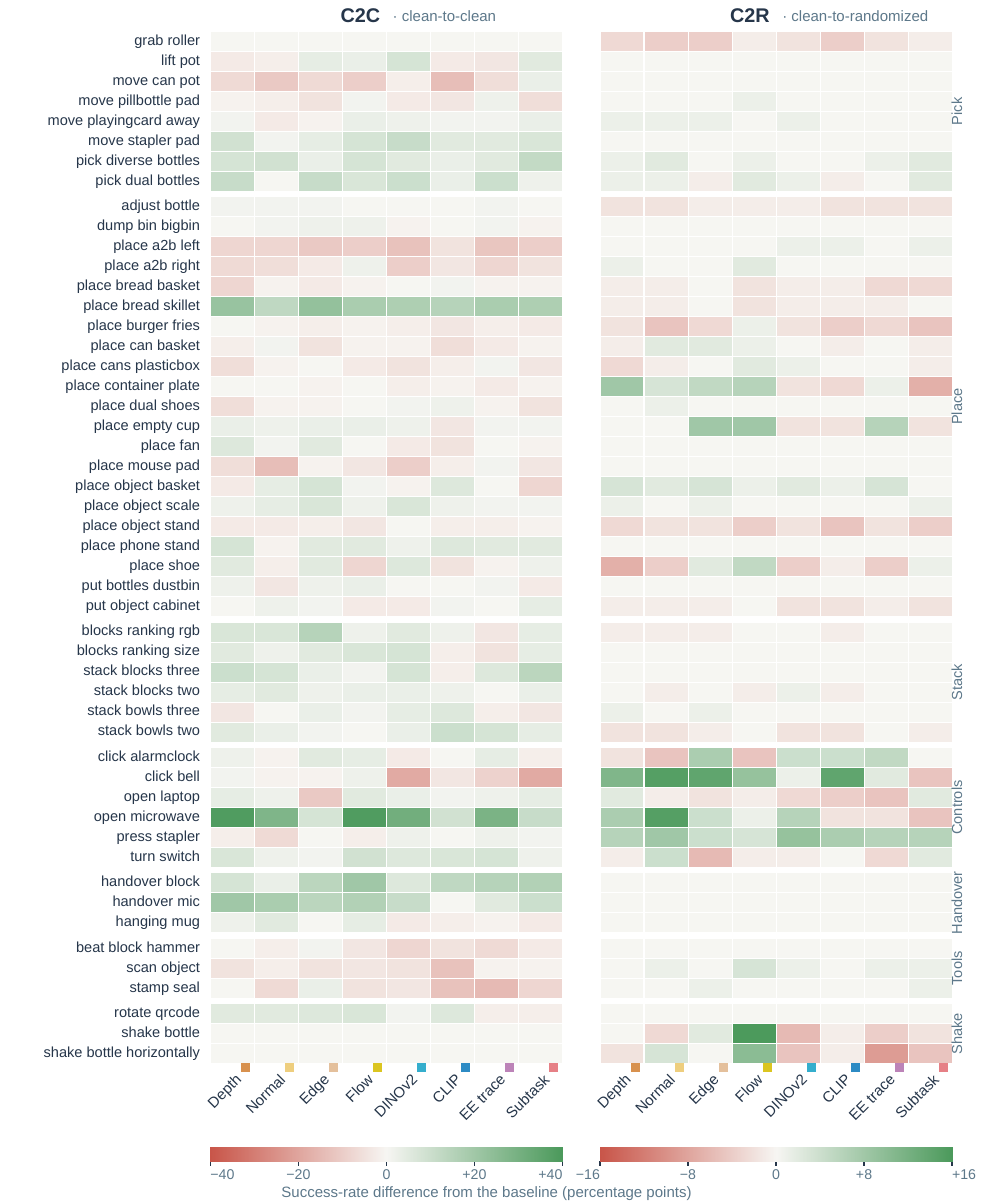}
  \caption{Per-task success-rate differences from the corresponding baseline ($\Delta^{\mathrm{desc}}$, in percentage points) for all eight auxiliary variants under C2C (left) and C2R (right). The panels share a task order grouped by family. The color scales are centered at zero and span $\pm40$ percentage points for C2C and $\pm16$ for C2R. Color intensity is relative to the scale of each panel. Green indicates an increase and red indicates a decrease.}
  \label{fig:task-delta-heatmap-c2c-c2r}
\end{figure}

\Cref{fig:radar-family-c2c} compares each auxiliary variant against the shared baseline within each family, while \Cref{fig:task-delta-heatmap-c2c-c2r} compares the per-task differences from the corresponding baseline in C2C and C2R. These views expose variation across tasks and families without attributing its cause; all differences are descriptive contrasts relative to the shared baseline (cf.\ \Cref{sec:results}).

\section{Episode Records, Resume, and Merge Rules}
\label{app:episode-schema}

Each evaluation episode is logged as an atomic record with the fields listed in Table~\ref{tab:episode-schema}. The unique logical key is the setting, variant, task, and admitted episode identifier; attempt numbers distinguish retries without changing that identity.

\begin{table}[h]
  \centering
  \caption{Fields recorded for each evaluation episode.}
  \label{tab:episode-schema}
  \reporttabularstyle
  \begin{tabularx}{0.78\linewidth}{@{}>{\raggedright\arraybackslash}p{0.2\linewidth}Y@{}}
    \toprule
    \textbf{Group} & \textbf{Fields} \\
    \midrule
    Identity & setting, variant, task, admitted episode ID, attempt ID \\
    Scene / language & scene seed, candidate ordinal, instruction and instruction ID \\
    Model & checkpoint path or digest, conversion manifest, inference configuration \\
    Outcome & terminal state, success flag, executed steps, task-specific success details \\
    Failure class & policy failure, expert/setup rejection, infrastructure error, interrupted attempt \\
    Runtime & worker/shard, timestamps, evaluator revision, renderer/runtime identifier \\
    Artifacts & raw log and optional video references; artifact presence is not success evidence \\
    \bottomrule
  \end{tabularx}
\end{table}

Interrupted workers resume from the stored records without overwriting the task's seed stream, and infrastructure retries reuse the same admitted scene and instruction. Merging rejects conflicting terminal records for the same logical episode and checks that each task has exactly 100 distinct completed episodes. The reported results are computed from this deduplicated set of completed episodes rather than from the raw attempt logs. All variants are evaluated on the same admitted scenes and instructions, identified by task, episode ID, and scene seed.

\Needspace{5\baselineskip}
\section{Exporting RoboTwin Policies for Evaluation}
\label{app:checkpoint}

Both C2C and C2R use the same final training checkpoint (step 5,360) for each variant. The trainer's distributed checkpoint stores the state needed to resume training, including optimizer state and the data cursor. The inference export starts from the full model weights in the canonical \texttt{model.safetensors} file and reads the training step from its companion manifest. These weights can also be recovered from the distributed checkpoint with the DCP-to-canonical exporter.

\paragraph{Weight conversion.}
The canonical-to-upstream exporter maps the trained video and action experts into the \FastWAM\ loader's parameter layout and splits packed attention projections into their individual tensors where required. Each auxiliary recipe specifies the training-only tensors to omit. For example, the optical-flow recipe omits its target adapter and prediction head, while the DINOv2 recipe omits its prediction head. The converter takes the expected parameter names and shapes from an upstream checkpoint and takes the parameter values from the learned policy. It rejects unmapped source tensors, missing target tensors, and shape mismatches before writing the inference checkpoint.

\paragraph{Evaluation inputs.}
The evaluator loads the exported checkpoint with the same clean-training normalization statistics in both settings. Each policy receives the current RGB views, a 14-dimensional joint state, and the task instruction, and predicts a chunk of 14-dimensional joint-position commands. These inputs suffice because the annotation targets supervise the shared weights only during training. Each export is validated by loading it under the evaluation configuration and confirming that a prediction returns a finite action chunk of the expected shape. The checkpoint digest and inference configuration are stored with the episode records described in \Cref{app:episode-schema}.

\Needspace{5\baselineskip}
\section{Reading Source-Aligned Annotations}
\label{app:annotation-schema}

The annotations of an episode are located by dataset leaf and camera. Frame-level records are joined to the source on \texttt{episode\_index} and \texttt{frame\_index}, and the retained \texttt{index}, \texttt{timestamp}, and \texttt{task\_index} fields, where present, provide a cross-check. Video frame ranges are resolved through the source-to-output metadata, because chunk and file numbers can differ across products. For sampled features, the decoded timestamp identifies the observation and the letterbox geometry maps its patch grid to the source image. \Cref{tab:annotation-schema} gives the decoding rules.

\begin{table}[!ht]
  \centering
  \caption{How to decode and interpret the stored annotation values. Patch-grid sizes are given for a $448\times448$ model input.}
  \label{tab:annotation-schema}
  \reporttabularstyle
  \renewcommand{\arraystretch}{1.22}
  \begin{tabularx}{\linewidth}{@{}L{0.19\linewidth}L{0.245\linewidth}Y@{}}
    \toprule
    \textbf{Product} & \textbf{Stored representation} & \textbf{Reading rule} \\
    \midrule
    \pchip{Depth}Depth & 12-bit log codes in lossless HEVC &
      \titem Decode the native grayscale codes using the stored depth range and log shift to obtain depth in meters. \\
    \pchip{Normal}Surface normals & RGB direction video &
      \titem \textbf{Frame:} decode RGB components on $[-1,1]$ in the OpenCV optical frame.
      \titemx \textbf{Orientation:} directions are oriented toward the camera. \\
    \pchip{Edge}Edges & Grayscale HEVC &
      \titem The decoded intensities are a compressed view of the thresholded contours. \\
    \pchip{Flow}Optical flow & HSV-rendered H.264 video &
      \titem \textbf{Hue:} forward motion direction.
      \titemx \textbf{Brightness:} $\sqrt{\min(\lVert\mathbf{v}\rVert/c,1)}$ for displacement $\mathbf{v}$ in source pixels and cap $c$.
      \titemx The first frame of each episode carries a zero sentinel. \\
    \pchip{DINOv2}\pchip{CLIP}DINOv2 / CLIP & Sampled Arrow rows with FP16 global features and patch codes &
      \titem \textbf{DINOv2:} a $32\times32$ grid and a 768-D global feature.
      \titemx \textbf{CLIP:} a $28\times28$ grid and a 512-D global feature.
      \titemx Codes $0$--$8191$ index the VQ codebook; code $8192$ marks fully padded patches. \\
    \pchip{Instance}Instance masks and tracks & List of normalized $xyxy$ boxes, COCO mask RLE, and track IDs &
      \titem IDs are local to an episode and camera.
      \titemx Native and re-identified tracks are stored in separate namespaces. \\
    \pchip{Subtask}Subtasks and keyframes & Interval table and native temporal records &
      \titem \textbf{Subtasks:} join \texttt{subtasks\_flora} on the episode and the half-open source-frame range.
      \titemx \textbf{Keyframes:} native FLORA audit intervals have inclusive ends; use the stored mapping to recover their source-frame boundaries. \\
    \pchip{CameraPose}Camera pose & Row-major $4\times4$ transform &
      \titem \texttt{world\_T\_camera} maps from the OpenCV optical frame ($x$ right, $y$ down, $z$ forward) into the declared dataset reference frame. \\
    \pchip{EETrace}End-effector trace & Per-arm 3D point and projected 2D point &
      \titem \texttt{camera\_xyz\_m} and \texttt{world\_xyz\_m} give the same point in their respective frames.
      \titemx \texttt{centroid} gives source pixels, with null components for a behind-camera point. \\
    \bottomrule
  \end{tabularx}
\end{table}

\Needspace{5\baselineskip}
\paragraph{Missing observations.}
For instance tracks, a null list marks an unprocessed frame and an empty list marks a processed frame with zero detections. For DINOv2 and CLIP, an empty camera feature list marks a missing observation. In the calibration tables, unselected rows have a NaN camera matrix and a null end-effector record. These distinctions carry over into training masks.

\FloatBarrier
\Needspace{5\baselineskip}
\section{Interpreting Annotation Quality}
\label{app:annotation-boundaries}

\paragraph{Dense predictions and feature visualizations.}
The examples in \Cref{fig:annotation-preview} show spatial alignment and qualitative structure in selected frames. Depth in meters remains a model estimate whose scale depends on the checkpoint, and thin or small objects may be unresolved. Codec loss makes the normal and edge maps approximate. The optical-flow video clips large magnitudes and retains only a compressed visualization of forward motion. Quantitative motion or occlusion analysis requires the corresponding displacement or confidence fields, which the video does not store. The DINOv2 and CLIP colors encode PCA coordinates of decoded patch features and depend on the fitted projection.

\paragraph{Object tracks and subtask labels.}
An object must enter the proposed inventory and be segmented and propagated to appear as a track. Missing masks can arise at any of these stages, especially for small objects or objects visible in few frames. Re-identification can link existing records across views but cannot fill missing masks. Similarly, the subtask intervals describe phases after overlap resolution, merging, and source-time remapping. Interval coverage measures how much of the source timeline received labels. The timing of native boundaries and the correctness of the descriptions are separate questions.

\Needspace{3\baselineskip}
\paragraph{Camera poses and end-effector projections.}
For estimated poses, silhouette IoU on held-out frames measures agreement with segmented robot silhouettes and depends on both mask quality and the available robot geometry. Each published transform carries an explicit quality flag, and a structurally complete record may still fail the quality check. For recorded geometry, as in simulation exports, the annotator skips estimation, republishes the transforms under the same contract, and checks source alignment and transform validity. Under \texttt{report\_only}, a completed record can have a failed calibration quality flag, so quality-passed coverage uses the recorded flag. For each end effector, \texttt{in\_frame} records whether the projected point lies within the source image. Visibility additionally depends on occlusion.

The timing results in \Cref{app:annotation-efficiency} measure execution on the selected episodes. The policy results in \Cref{tab:policy-results} compare complete training recipes, including target construction and optimization. Estimating corpus-wide label accuracy would require independent references sampled across datasets, views, and tasks.

\section{Prior Uses of Annotation Signals}
\label{app:annotation-literature}
Table~\ref{tab:annotation-literature} lists representative uses of the structured visual, temporal, and geometric signals that DAP produces.

\begin{table}[!ht]
  \centering
  \caption{Representative uses of structured visual, temporal, and geometric signals in robot learning (2024--2026).}
  \label{tab:annotation-literature}
  \reporttabularstyle
  \renewcommand{\arraystretch}{1.22}
  \begin{tabularx}{\linewidth}{@{}L{0.175\linewidth}L{0.265\linewidth}Y@{}}
    \toprule
    \textbf{Study} & \textbf{Relevant modalities} & \textbf{Use in the study} \\
    \midrule
    \textbf{DreamVLA}\newline {\color{black!60}VLA, 2025~\citep{zhang2025dreamvla}} & Depth, DINOv2 and SAM features, motion cues &
      \titem Forecasts future depth, semantic features, and dynamic regions for action prediction.
      \titemx Tests dense optical-flow forecasting in an ablation. \\
    \textbf{ModAR}\newline {\color{black!60}WAM, 2026~\citep{hung2026modar}} & Depth, DINOv2 patch features, 2D point tracks &
      \titem Generates these future representations sequentially.
      \titemx Conditions action generation on the resulting predictions. \\
    \textbf{EgoWAM}\newline {\color{black!60}WAM, 2026~\citep{li2026egowam}} & DINOv2 patch features, camera poses, 3D scene flow &
      \titem Compares future DINOv2 features and dense 3D motion as world targets.
      \titemx Uses camera poses to stabilize the motion target. \\
    \textbf{FlowDreamer}\newline {\color{black!60}WM, 2026~\citep{guo2026flowdreamer}} & RGB-D, 3D scene flow &
      \titem Predicts action-conditioned 3D motion from RGB-D.
      \titemx Uses it to generate the next RGB frame. \\
    \textbf{CF-WAM}\newline {\color{black!60}WAM, 2026~\citep{yuan2026cfwam}} & Depth, DINOv3 features, tracked hand--object masks, end-effector trajectories &
      \titem Samples a future-state representation during training.
      \titemx Supervises a shared end-effector action space across human and robot data. \\
    \textbf{Cosmos-Transfer1}\newline {\color{black!60}WM, 2025~\citep{nvidia2025cosmostransfer}} & Canny edges, depth, video instance masks &
      \titem Uses these aligned maps as control inputs for conditional world-video generation. \\
    \textbf{RoboAtom}\newline {\color{black!60}VLA, 2026~\citep{wei2026roboatom}} & Time-aligned atomic-action labels and descriptions &
      \titem Uses segment labels to condition a low-level \(\pi_{0.5}\) policy.
      \titemx At deployment, a planner supplies the subtask instruction. \\
    \textbf{3D Diffuser Actor}\newline {\color{black!60}policy, 2024~\citep{ke2024diffuseractor}} & CLIP image features, depth, camera extrinsics, end-effector keyposes &
      \titem Lifts visual features into 3D using calibrated depth.
      \titemx Trains on trajectories segmented at detected end-effector keyposes. \\
    \bottomrule
  \end{tabularx}
  \tabnote{VLA: vision--language--action model; WAM: world-action model; WM: world model.}
\end{table}

\section{Filtering Parallelism: Full Numeric Sweep}
\label{app:filter-sweep}

Table~\ref{tab:filter-worker-scaling} reports the complete two-level parallelism sweep referenced in Section~\ref{sec:filter-experiments}; Figure~\ref{fig:filter-scaling} visualizes the same data.

\begin{table}[!ht]
  \centering
  \caption{Two-level filtering parallelism on ABC-130K (full numeric sweep; Figure~\ref{fig:filter-scaling} visualizes these values).}
  \label{tab:filter-worker-scaling}
  \reporttabularstyle
  \renewcommand{\arraystretch}{1.2}
  \begin{tabular*}{0.86\linewidth}{@{\extracolsep{\fill}}ccccc@{}}
    \toprule
    & \multicolumn{4}{c}{\textbf{Processes per task}} \\
    \cmidrule(lr){2-5}
    \textbf{Concurrent tasks} & \textbf{1} & \textbf{2} & \textbf{4} & \textbf{8} \\
    \midrule
    1 & 1948.83 / 3.11 & 1254.70 / 5.07 & 873.97 / 7.75 & 712.04 / 10.80 \\
    2 & 979.46 / 6.22 & 620.02 / 10.22 & 453.12 / 15.31 & 357.04 / 21.72 \\
    4 & 498.17 / 12.37 & 309.71 / 20.45 & 224.46 / 30.77 & 188.42 / 44.57 \\
    8 & 249.59 / 24.70 & 160.28 / 40.34 & \textbf{115.90} / 60.96 & 131.26 / \textbf{72.59} \\
    \bottomrule
  \end{tabular*}
  \tabnote{Each cell reports execution time (s) / mean CPU utilization (\% of 32 CPUs). Bold marks the shortest execution time and the highest mean CPU utilization.}
\end{table}

\section{Annotation Efficiency Timelines}
\label{app:annotation-efficiency}

\begin{figure}[!ht]
  \centering
  \includegraphics[width=\linewidth]{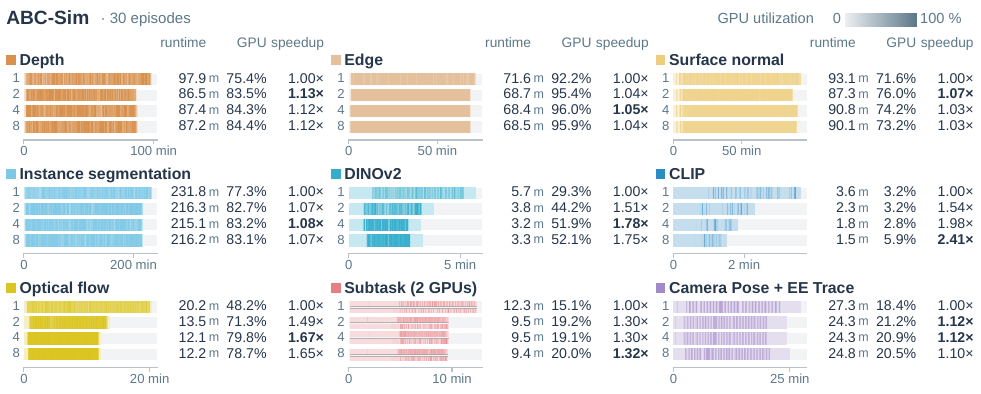}
  \caption{Annotation efficiency timelines on ABC-Sim~\citep{allshire2026abc} (30 episodes).}
  \label{fig:annotation-overlap-abc-sim}
\end{figure}

\begin{figure}[p]
  \centering
  \includegraphics[width=\linewidth]{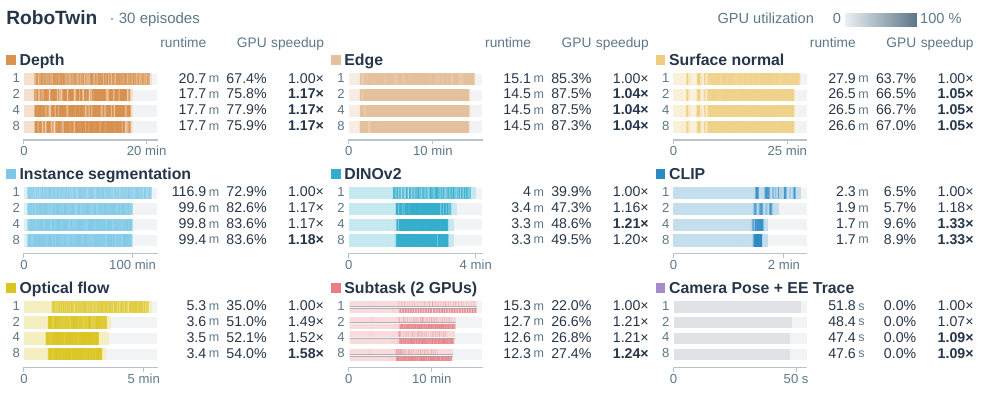}
  \caption{Annotation efficiency timelines on RoboTwin~\citep{Mu_2025_CVPR,chen2025robotwin} (30 episodes).}
  \label{fig:annotation-overlap-robotwin}
\end{figure}

\begin{figure}[p]
  \centering
  \includegraphics[width=\linewidth]{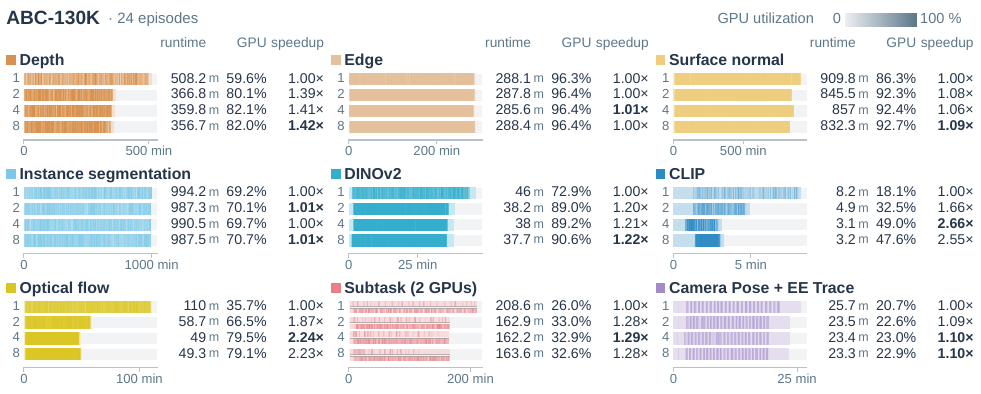}
  \caption{Annotation efficiency timelines on ABC-130K~\citep{allshire2026abc} (24 episodes).}
  \label{fig:annotation-overlap-abc-130k}
\end{figure}

\begin{figure}[p]
  \centering
  \includegraphics[width=\linewidth]{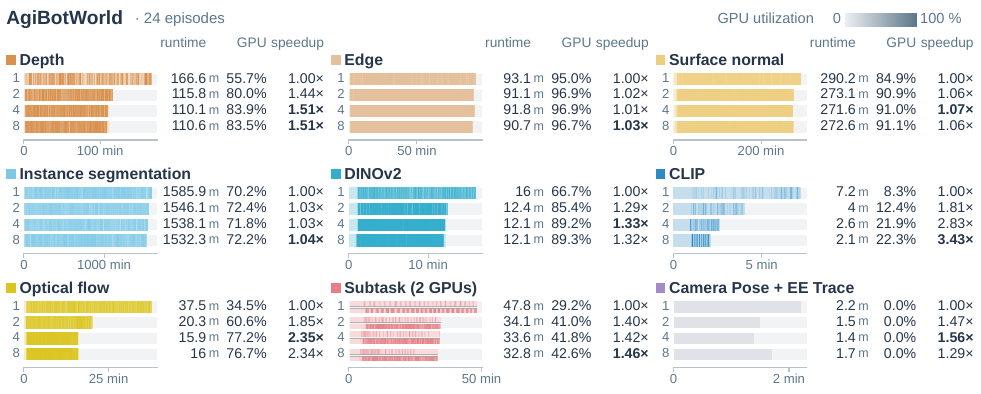}
  \caption{Annotation efficiency timelines on AgiBotWorld~\citep{world2025agibot} (24 episodes).}
  \label{fig:annotation-overlap-agibotworld}
\end{figure}

Figures~\ref{fig:annotation-overlap-abc-sim}, \ref{fig:annotation-overlap-robotwin}, \ref{fig:annotation-overlap-abc-130k}, and~\ref{fig:annotation-overlap-agibotworld} detail the nine annotation nodes evaluated in Section~\ref{sec:annotation-efficiency}. Each strip is one run at an in-flight limit of 1, 2, 4, or 8; its shade gives GPU utilization from 0\% (light) to 100\% (dark), in the color of the node's annotation product (the Camera Pose color for Camera Pose + EE Trace). Time axes are in minutes, except Camera Pose + EE Trace on RoboTwin, which is in seconds. The strips retain the original approximately one-second GPU samples.

The numerical summaries in Figures~\ref{fig:annotation-overlap-abc-sim}, \ref{fig:annotation-overlap-robotwin}, \ref{fig:annotation-overlap-abc-130k}, and~\ref{fig:annotation-overlap-agibotworld} report end-to-end runtime, mean GPU utilization, and speedup relative to an in-flight limit of~1 for the same node; the highest speedup at limits 2--8 is set in bold, ties at two decimals included. End-to-end runtime includes startup and model initialization. For Subtask, the two GPU traces are shown separately, and the reported utilization is their mean. Pale gray strips indicate zero GPU utilization for Camera Pose + EE Trace on RoboTwin and AgiBotWorld. Each configuration was measured once.

\FloatBarrier

%% file: refs.bib
@article{allshire2026abc,
  title   = {Scalable Behavior Cloning with Open Data, Training, and Evaluation},
  author  = {Allshire, Arthur and Singh, Himanshu Gaurav and Singh, Ritvik and Rashid, Adam and Choi, Hongsuk and McAllister, David and Yu, Justin and Chen, Yiyuan and Huang, Huang and Abbeel, Pieter and others},
  journal = {arXiv preprint arXiv:2606.27375},
  year    = {2026},
  url     = {https://arxiv.org/abs/2606.27375}
}

@misc{blackforest2025flux2,
  title = {{FLUX.2}: Frontier Visual Intelligence},
  author = {{Black Forest Labs}},
  year = {2025},
  howpublished = {Black Forest Labs blog},
  url = {https://bfl.ai/blog/flux-2}
}

@inproceedings{chung2023unimax,
  title     = {{UniMax}: Fairer and More Effective Language Sampling for Large-Scale Multilingual Pretraining},
  author    = {Chung, Hyung Won and Constant, Noah and Garcia, Xavier and Roberts, Adam and Tay, Yi and Narang, Sharan and Firat, Orhan},
  booktitle = {International Conference on Learning Representations},
  year      = {2023},
  url       = {https://arxiv.org/abs/2304.09151}
}

@inproceedings{loshchilov2019adamw,
  title     = {Decoupled Weight Decay Regularization},
  author    = {Loshchilov, Ilya and Hutter, Frank},
  booktitle = {International Conference on Learning Representations},
  year      = {2019},
  url       = {https://arxiv.org/abs/1711.05101}
}

@inproceedings{radford2021clip,
  title     = {Learning Transferable Visual Models from Natural Language Supervision},
  author    = {Radford, Alec and Kim, Jong Wook and Hallacy, Chris and Ramesh, Aditya and Goh, Gabriel and Agarwal, Sandhini and Sastry, Girish and Askell, Amanda and Mishkin, Pamela and Clark, Jack and others},
  booktitle = {Proceedings of the 38th International Conference on Machine Learning},
  pages     = {8748--8763},
  year      = {2021},
  volume    = {139},
  series    = {Proceedings of Machine Learning Research},
  publisher = {PMLR},
  url       = {https://proceedings.mlr.press/v139/radford21a.html}
}

@article{yuan2026fastwam,
  title   = {{Fast-WAM}: Do World Action Models Need Test-time Future Imagination?},
  author  = {Yuan, Tianyuan and Dong, Zibin and Liu, Yicheng and Zhao, Hang},
  journal = {arXiv preprint arXiv:2603.16666},
  year    = {2026},
  url     = {https://arxiv.org/abs/2603.16666}
}

@inproceedings{Mu_2025_CVPR,
  title     = {{RoboTwin}: Dual-Arm Robot Benchmark with Generative Digital Twins},
  author    = {Mu, Yao and Chen, Tianxing and Chen, Zanxin and Peng, Shijia and Lan, Zhiqian and Gao, Zeyu and Liang, Zhixuan and Yu, Qiaojun and Zou, Yude and Xu, Mingkun and others},
  booktitle = {Proceedings of the Computer Vision and Pattern Recognition Conference (CVPR)},
  pages     = {27649--27660},
  year      = {2025}
}

@article{chen2025robotwin,
  title   = {{RoboTwin} 2.0: A Scalable Data Generator and Benchmark with Strong Domain Randomization for Robust Bimanual Robotic Manipulation},
  author  = {Chen, Tianxing and Chen, Zanxin and Chen, Baijun and Cai, Zijian and Liu, Yibin and Li, Zixuan and Liang, Qiwei and Lin, Xianliang and Ge, Yiheng and Gu, Zhenyu and others},
  journal = {arXiv preprint arXiv:2506.18088},
  year    = {2025},
  url     = {https://arxiv.org/abs/2506.18088}
}

@article{wan2025wan,
  title   = {Wan: Open and Advanced Large-Scale Video Generative Models},
  author  = {{Wan Team} and Wang, Ang and Ai, Baole and Wen, Bin and Mao, Chaojie and Xie, Chen-Wei and Chen, Di and others},
  journal = {arXiv preprint arXiv:2503.20314},
  year    = {2025},
  url     = {https://arxiv.org/abs/2503.20314}
}

@article{oquab2024dinov2,
  title   = {{DINOv2}: Learning Robust Visual Features without Supervision},
  author  = {Oquab, Maxime and Darcet, Timoth{\'e}e and Moutakanni, Th{\'e}o and Vo, Huy and Szafraniec, Marc and Khalidov, Vasil and Fernandez, Pierre and Haziza, Daniel and Massa, Francisco and El-Nouby, Alaaeldin and others},
  journal = {Transactions on Machine Learning Research},
  year    = {2024},
  url     = {https://arxiv.org/abs/2304.07193}
}

@inproceedings{lin2025depth,
  title     = {{Depth Anything 3}: Recovering the Visual Space from Any Views},
  author    = {Lin, Haotong and Chen, Sili and Liew, Jun Hao and Chen, Donny Y. and Li, Zhenyu and Zhao, Yang and Peng, Sida and Guo, Hengkai and Zhou, Xiaowei and Shi, Guang and others},
  booktitle = {International Conference on Learning Representations},
  year      = {2026},
  url       = {https://arxiv.org/abs/2511.10647}
}

@article{li2026transnormal2,
  title   = {{TransNormal-2}: Geometry-Grounded Rectified Flow with Edge-Aware Decoding for Precise Normal Estimation},
  author  = {Li, Mingwei and Yang, Yi and Fan, Hehe},
  journal = {arXiv preprint arXiv:2609.06665},
  year    = {2026},
  url     = {https://arxiv.org/abs/2609.06665}
}

@inproceedings{liufu2025sauge,
  title = {{SAUGE}: Taming {SAM} for Uncertainty-Aligned Multi-Granularity Edge Detection},
  author = {Liufu, Xing and Tan, Chaolei and Lin, Xiaotong and Qi, Yonggang and Li, Jinxuan and Hu, Jian-Fang},
  booktitle = {Proceedings of the AAAI Conference on Artificial Intelligence},
  year = {2025},
  doi = {10.1609/aaai.v39i6.32615},
  url = {https://arxiv.org/abs/2412.12892}
}

@inproceedings{cetinkaya2026matched,
  title = {{MatchED}: Crisp Edge Detection Using End-to-End, Matching-based Supervision},
  author = {Cetinkaya, Bedrettin and Kalkan, Sinan and Akbas, Emre},
  booktitle = {Proceedings of the IEEE/CVF Conference on Computer Vision and Pattern Recognition},
  year = {2026},
  url = {https://arxiv.org/abs/2602.20689}
}

@inproceedings{bargatin2026freeflow,
  title = {{FreeFlow}: A Bias-free Hierarchical Transformer for Optical Flow Estimation},
  author = {Bargatin, Vladislav and Yakovenko, Alexander and Abud, Khaled and Vatolin, Dmitriy},
  booktitle = {European Conference on Computer Vision},
  year = {2026},
  doi = {10.1007/978-3-032-37132-4_11},
  url = {https://arxiv.org/abs/2609.11486}
}

@inproceedings{mizrahi2023fourm,
  title = {{4M}: Massively Multimodal Masked Modeling},
  author = {Mizrahi, David and Bachmann, Roman and Kar, O{\u{g}}uzhan Fatih and Yeo, Teresa and Gao, Mingfei and Dehghan, Afshin and Zamir, Amir},
  booktitle = {Advances in Neural Information Processing Systems},
  year = {2023},
  url = {https://arxiv.org/abs/2312.06647}
}

@inproceedings{bachmann2024fourm21,
  title = {{4M-21}: An Any-to-Any Vision Model for Tens of Tasks and Modalities},
  author = {Bachmann, Roman and Kar, O{\u{g}}uzhan Fatih and Mizrahi, David and Garjani, Ali and Gao, Mingfei and Griffiths, David and Hu, Jiaming and Dehghan, Afshin and Zamir, Amir},
  booktitle = {Advances in Neural Information Processing Systems},
  year = {2024},
  url = {https://arxiv.org/abs/2406.09406}
}

@inproceedings{kirillov2023sam,
  title = {Segment Anything},
  author = {Kirillov, Alexander and Mintun, Eric and Ravi, Nikhila and Mao, Hanzi and Rolland, Chloe and Gustafson, Laura and Xiao, Tete and Whitehead, Spencer and Berg, Alexander C. and Lo, Wan-Yen and others},
  booktitle = {Proceedings of the IEEE/CVF International Conference on Computer Vision},
  pages = {4015--4026},
  year = {2023},
  url = {https://openaccess.thecvf.com/content/ICCV2023/html/Kirillov_Segment_Anything_ICCV_2023_paper.html}
}

@inproceedings{carion2026sam,
  title     = {{SAM~3}: Segment Anything with Concepts},
  author    = {Carion, Nicolas and Gustafson, Laura and Hu, Yuan-Ting and Debnath, Shoubhik and Hu, Ronghang and Suris Coll-Vinent, Didac and Ryali, Chaitanya and Alwala, Kalyan Vasudev and Khedr, Haitham and Huang, Andrew and others},
  booktitle = {International Conference on Learning Representations},
  year      = {2026},
  url       = {https://arxiv.org/abs/2511.16719}
}

@misc{meta2026sam31,
  title = {{SAM 3.1} Release Notes},
  author = {{Meta}},
  year = {2026},
  howpublished = {Official software release},
  url = {https://github.com/facebookresearch/sam3/blob/main/RELEASE_SAM3p1.md},
  note = {Accessed November 3, 2026}
}

@article{bai2025qwen3vl,
  title   = {{Qwen3-VL} Technical Report},
  author  = {Bai, Shuai and Cai, Yuxuan and Chen, Ruizhe and Chen, Keqin and Chen, Xionghui and Cheng, Zesen and Deng, Lianghao and Ding, Wei and Gao, Chang and Ge, Chunjiang and others},
  journal = {arXiv preprint arXiv:2511.21631},
  year    = {2025},
  url     = {https://arxiv.org/abs/2511.21631}
}

@article{leng2026flora,
  title   = {{FLORA}: An Open Model Suite for Scaling Robotics Data Engines},
  author  = {Leng, Sicong and Man, Yunze and Li, Zhiqi and Wang, Jing and Zhang, Yuhe and Punamiya, Ryan and Patki, Siddharth and Zheng, Kaiyuan and Cao, Zi-ang and Yu, Zhiding and others},
  journal = {arXiv preprint arXiv:2610.31779},
  year    = {2026},
  url     = {https://arxiv.org/abs/2610.31779}
}

@inproceedings{octo2024,
  title = {Octo: An Open-Source Generalist Robot Policy},
  author = {{Octo Model Team} and Dibya Ghosh and Homer Walke and Karl Pertsch and Kevin Black and Oier Mees and others},
  booktitle = {Proceedings of Robotics: Science and Systems},
  address = {Delft, Netherlands},
  year = {2024},
  url = {https://www.roboticsproceedings.org/rss20/p090.pdf}
}

@misc{phillips2025ares,
  title = {{ARES}: Automatic Robot Evaluation System},
  author = {Phillips, Jacob},
  year = {2025},
  howpublished = {Open-source software, Apache-2.0},
  url = {https://github.com/jacobphillips99/ares}
}

@misc{capuano2025lerobotv3,
  title = {{LeRobotDataset v3.0}: Bringing large-scale datasets to {LeRobot}},
  author = {Francesco Capuano and Michel Aractingi and Quentin Lhoest and Caroline Pascal and Pepijn Kooijmans and Jade Choghari and Remi Cadene and Simon Alibert and Adil Zouitine and others},
  year = {2025},
  howpublished = {Hugging Face Blog},
  url = {https://huggingface.co/blog/lerobot-datasets-v3},
  note = {Published September 16, 2025}
}

@misc{huggingface_lerobotv3_docs,
  title = {{LeRobotDataset v3.0}},
  author = {{Hugging Face}},
  year = {2025},
  howpublished = {LeRobot documentation},
  url = {https://huggingface.co/docs/lerobot/lerobot-dataset-v3},
  note = {Accessed November 3, 2026}
}

@article{yuan2026qwenrobotmanip,
  title   = {{Qwen-RobotManip} Technical Report: Alignment Unlocks Scale for Robotic Manipulation Foundation Models},
  author  = {Yuan, Haoqi and Liang, Zhixuan and Chen, Anzhe and Wang, Ye and Li, Haoyang and Lin, Pei and Huang, Yiyang and Lei, Zixing and Zhang, Tong and Zhang, Jiazhao and others},
  journal = {arXiv preprint arXiv:2606.17846},
  year    = {2026},
  url     = {https://arxiv.org/abs/2606.17846}
}

@article{chen2023easyhec,
  title = {{EasyHeC}: Accurate and Automatic Hand-eye Calibration via Differentiable Rendering and Space Exploration},
  author = {Chen, Linghao and Qin, Yuzhe and Zhou, Xiaowei and Su, Hao},
  journal = {IEEE Robotics and Automation Letters},
  volume = {8},
  pages = {7234--7241},
  year = {2023},
  doi = {10.1109/LRA.2023.3315551},
  url = {https://arxiv.org/abs/2305.01191}
}

@article{laine2020nvdiffrast,
  title = {Modular Primitives for High-Performance Differentiable Rendering},
  author = {Laine, Samuli and Hellsten, Janne and Karras, Tero and Seol, Yeongho and Lehtinen, Jaakko and Aila, Timo},
  journal = {ACM Transactions on Graphics},
  volume = {39},
  number = {6},
  year = {2020},
  url = {https://arxiv.org/abs/2011.03277}
}

@inproceedings{kim2024openvla,
  title     = {{OpenVLA}: An Open-Source Vision-Language-Action Model},
  author    = {Kim, Moo Jin and Pertsch, Karl and Karamcheti, Siddharth and Xiao, Ted and Balakrishna, Ashwin and Nair, Suraj and Rafailov, Rafael and Foster, Ethan and Sanketi, Pannag and Vuong, Quan and others},
  booktitle = {Proceedings of the 8th Conference on Robot Learning},
  series    = {Proceedings of Machine Learning Research},
  volume    = {270},
  pages     = {2679--2713},
  publisher = {PMLR},
  year      = {2025},
  url       = {https://proceedings.mlr.press/v270/kim25c.html}
}

@article{intelligence2025pi_,
  title = {{$\pi_{0.5}$}: A vision-language-action model with open-world generalization},
  author = {{Physical Intelligence} and Black, Kevin and Brown, Noah and Darpinian, James and Dhabalia, Karan and Driess, Danny and Esmail, Adnan and Equi, Michael and Finn, Chelsea and Fusai, Niccolo and others},
  journal = {arXiv preprint arXiv:2504.16054},
  year = {2025},
  url     = {https://arxiv.org/abs/2504.16054}
}

@inproceedings{o2024open,
  title={Open {X}-Embodiment: Robotic Learning Datasets and {RT-X} Models},
  author={O’Neill, Abby and Rehman, Abdul and Maddukuri, Abhiram and Gupta, Abhishek and Padalkar, Abhishek and Lee, Abraham and Pooley, Acorn and Gupta, Agrim and Mandlekar, Ajay and Jain, Ajinkya and others},
  booktitle={2024 IEEE International Conference on Robotics and Automation (ICRA)},
  pages={6892--6903},
  year={2024},
  organization={IEEE}
}

@inproceedings{khazatsky2024droid,
  title     = {{DROID}: A Large-Scale In-The-Wild Robot Manipulation Dataset},
  author    = {Khazatsky, Alexander and Pertsch, Karl and Nair, Suraj and Balakrishna, Ashwin and Dasari, Sudeep and Karamcheti, Siddharth and Nasiriany, Soroush and Srirama, Mohan Kumar and Chen, Lawrence Yunliang and Ellis, Kirsty and others},
  booktitle = {Proceedings of Robotics: Science and Systems},
  address   = {Delft, Netherlands},
  year      = {2024},
  url       = {https://www.roboticsproceedings.org/rss20/p120.pdf}
}

@inproceedings{world2025agibot,
  title        = {{AgiBot World Colosseo}: A Large-Scale Manipulation Platform for Scalable and Intelligent Embodied Systems},
  author       = {{AgiBot-World-Contributors} and Bu, Qingwen and Cai, Jisong and Chen, Li and Cui, Xiuqi and Ding, Yan and Feng, Siyuan and Gao, Shenyuan and He, Xindong and Hu, Xuan and others},
  booktitle    = {2025 IEEE/RSJ International Conference on Intelligent Robots and Systems (IROS)},
  pages        = {3549--3556},
  year         = {2025},
  organization = {IEEE},
  doi          = {10.1109/IROS60139.2025.11247088}
}

@inproceedings{hejna2025robot,
  title     = {Robot Data Curation with Mutual Information Estimators},
  author    = {Hejna, Joey and Mirchandani, Suvir and Balakrishna, Ashwin and Xie, Annie and Wahid, Ayzaan and Tompson, Jonathan and Sanketi, Pannag and Shah, Dhruv and Devin, Coline and Sadigh, Dorsa},
  booktitle = {Proceedings of Robotics: Science and Systems},
  address   = {Los Angeles, CA, USA},
  year      = {2025},
  doi       = {10.15607/rss.2025.xxi.023},
  url       = {https://www.roboticsproceedings.org/rss21/p023.pdf}
}

@inproceedings{agia2025cupid,
  title     = {{CUPID}: Curating Data Your Robot Loves with Influence Functions},
  author    = {Agia, Christopher and Sinha, Rohan and Yang, Jingyun and Antonova, Rika and Pavone, Marco and Nishimura, Haruki and Itkina, Masha and Bohg, Jeannette},
  booktitle = {Proceedings of the 9th Conference on Robot Learning},
  series    = {Proceedings of Machine Learning Research},
  volume    = {305},
  pages     = {2907--2932},
  publisher = {PMLR},
  year      = {2025},
  url       = {https://proceedings.mlr.press/v305/agia25a.html}
}

@inproceedings{zhang2026scizor,
  title={{SCIZOR}: A Self-Supervised Approach to Data Curation for Large-Scale Imitation Learning},
  author={Zhang, Yu and Xie, Yuqi and Liu, Huihan and Shah, Rutav and Wan, Michael and Fan, Linxi Jim and Zhu, Yuke},
  booktitle={2026 IEEE International Conference on Robotics and Automation (ICRA)},
  pages={23854--23861},
  year={2026},
  organization={IEEE}
}

@article{shi2026diversity,
  title={Is Diversity All You Need for Scalable Robotic Manipulation?},
  author={Shi, Modi and Chen, Li and Chen, Jin and Lu, Yuxiang and Liu, Chiming and Ren, Guanghui and Luo, Ping and Huang, Di and Yao, Maoqing and Li, Hongyang},
  journal={IEEE Transactions on Robotics},
  year={2026},
  publisher={IEEE}
}

@inproceedings{zawalski2024robotic,
  title     = {Robotic Control via Embodied Chain-of-Thought Reasoning},
  author    = {Zawalski, Micha{\l} and Chen, William and Pertsch, Karl and Mees, Oier and Finn, Chelsea and Levine, Sergey},
  booktitle = {Proceedings of the 8th Conference on Robot Learning},
  series    = {Proceedings of Machine Learning Research},
  volume    = {270},
  pages     = {3157--3181},
  publisher = {PMLR},
  year      = {2025},
  url       = {https://proceedings.mlr.press/v270/zawalski25a.html}
}

@inproceedings{zhang2025dreamvla,
  title={{DreamVLA}: A Vision-Language-Action Model Dreamed with Comprehensive World Knowledge},
  author={Zhang, Wenyao and Liu, Hongsi and Qi, Zekun and Wang, Yunnan and Yu, Xinqiang and Zhang, Jiazhao and Dong, Runpei and He, Jiawei and Wang, He and others},
  booktitle={Advances in Neural Information Processing Systems},
  volume={38},
  pages={24195--24228},
  year={2025},
  url={https://arxiv.org/abs/2507.04447}
}

@article{wei2026roboatom,
  title={{RoboAtom}: Large-scale Atomic-Action Supervision for Robot Learning},
  author={Wei, Xueyuan and Wang, Xuanxu and Li, Xudong and He, Yuping and Gan, Wanshui and Peng, Jiaqi and Guo, Wenqi and Zhou, Jianjun and Dong, Junting and Shen, Chunhua and others},
  journal={arXiv preprint arXiv:2610.40207},
  year={2026},
  url={https://arxiv.org/abs/2610.40207}
}

@inproceedings{li2026egowam,
  title={{EgoWAM}: World Action Models Beyond Pixels with In-the-Wild Egocentric Human Data},
  author={Li, Baoyu and Yin, Xinchen and Lin, Mengying and Zhang, Yixin and Xu, Danfei},
  booktitle={Robot World Models Workshop at Robotics: Science and Systems (RSS)},
  year={2026},
  url={https://arxiv.org/abs/2607.08436}
}

@article{hung2026modar,
  title={Modality-Autoregressive World-Action Models},
  author={Hung, Adam and Duisterhof, Bardienus P. and Ramanan, Deva and Ichnowski, Jeffrey},
  journal={arXiv preprint arXiv:2609.17524},
  year={2026},
  url={https://arxiv.org/abs/2609.17524}
}

@article{yuan2026cfwam,
  title={From World Models to World Action Models: Rethinking Next-State Prediction},
  author={Yuan, Tingyu and Ji, Ziming and Guan, Biaoliang and Ye, Wen and Tian, Wenrui and Gu, Zhaopeng and Zhang, Feihong and Yang, Xu and Huang, Yan and Li, Zhaowen and others},
  journal={arXiv preprint arXiv:2609.34414},
  year={2026},
  url={https://arxiv.org/abs/2609.34414}
}

@article{guo2026flowdreamer,
  title={{FlowDreamer}: A {RGB-D} World Model With Flow-Based Motion Representations for Robot Manipulation},
  author={Guo, Jun and Ma, Xiaojian and Wang, Yikai and Yang, Min and Liu, Huaping and Li, Qing},
  journal={IEEE Robotics and Automation Letters},
  year={2026},
  doi={10.1109/LRA.2026.3653273},
  url={https://arxiv.org/abs/2505.10075}
}

@article{nvidia2025cosmostransfer,
  title={{Cosmos-Transfer1}: Conditional World Generation with Adaptive Multimodal Control},
  author={{NVIDIA}},
  journal={arXiv preprint arXiv:2503.14492},
  year={2025},
  url={https://arxiv.org/abs/2503.14492}
}

@inproceedings{ke2024diffuseractor,
  title     = {{3D Diffuser Actor}: Policy Diffusion with {3D} Scene Representations},
  author    = {Ke, Tsung-Wei and Gkanatsios, Nikolaos and Fragkiadaki, Katerina},
  booktitle = {Proceedings of the 8th Conference on Robot Learning},
  series    = {Proceedings of Machine Learning Research},
  volume    = {270},
  pages     = {1949--1974},
  publisher = {PMLR},
  year      = {2025},
  url       = {https://proceedings.mlr.press/v270/ke25a.html}
}

@misc{nvidia2025cosmoscurator,
  author = {{NVIDIA}},
  title = {{Cosmos Curator}: A Toolkit for Curating Physical {AI} Training Data},
  year = {2025},
  howpublished = {Software repository},
  url = {https://github.com/NVIDIA/cosmos-curator}
}

@article{savitzky1964smoothing,
  title   = {Smoothing and Differentiation of Data by Simplified Least Squares Procedures},
  author  = {Savitzky, Abraham and Golay, M. J. E.},
  journal = {Analytical Chemistry},
  volume  = {36},
  number  = {8},
  pages   = {1627--1639},
  year    = {1964},
  doi     = {10.1021/ac60214a047}
}

@book{tukey1977eda,
  title     = {Exploratory Data Analysis},
  author    = {Tukey, John W.},
  publisher = {Addison-Wesley},
  address   = {Reading, MA},
  year      = {1977}
}
